\documentclass[11pt]{article}

\newif\ifreview
\reviewfalse
\ifreview
  \usepackage[review]{acl}
  \newcommand{\sys}{Joot}
\else
  \usepackage[preprint]{acl}
  \newcommand{\sys}{Ancoda}
\fi

\usepackage{fontspec}
\usepackage{iftex}
\ifluatex
  \newfontfamily\devfont{NotoSerifDevanagari-Regular.ttf}[Path=fonts/, Renderer=HarfBuzz, Script=Devanagari, Scale=0.88]
\else
  \newfontfamily\devfont{NotoSerifDevanagari-Regular.ttf}[Path=fonts/, Script=Devanagari, Scale=0.88]
\fi
\newcommand{\dev}[1]{{\devfont #1}}

\usepackage{microtype}
\usepackage{amsmath}
\usepackage{booktabs}
\usepackage{array}
\usepackage{graphicx}
\usepackage{xcolor}
\usepackage{pgfplots}
\pgfplotsset{compat=1.18}
\usetikzlibrary{positioning,arrows.meta,calc,fit}

\definecolor{ourscol}{HTML}{0B7A4B}
\definecolor{oursink}{HTML}{075C38}
\definecolor{rivalcol}{HTML}{7A7F7C}
\definecolor{aheadcol}{HTML}{C8501E}
\definecolor{gridcol}{HTML}{E3E6E4}
\definecolor{softgreen}{HTML}{DDF1E7}
\definecolor{softorange}{HTML}{FBE3D6}
\definecolor{softgrey}{HTML}{EEF0EF}

\newcommand{\win}{\textcolor{oursink}{$\blacktriangledown$}}
\newcommand{\lose}{\textcolor{aheadcol}{$\triangle$}}
\newcommand{\tie}{\textcolor{rivalcol}{$\circ$}}
\usepackage{amssymb}
\usepackage{placeins}
\usepackage{xurl}

\pgfplotsset{
  ours/.style={only marks, mark=diamond*, mark size=2.8pt, color=ourscol},
  rival/.style={only marks, mark=*, mark size=1.8pt, color=rivalcol},
  ahead/.style={only marks, mark=*, mark size=1.8pt, color=aheadcol},
  gapo/.style={no marks, line width=1.3pt, color=aheadcol!30},
  offmark/.style={only marks, mark=triangle*, mark size=2.2pt, mark options={rotate=-90}, color=rivalcol},
  gap/.style={no marks, line width=1.1pt, color=black!22},
  eng/.style={only marks, mark=o, mark size=1.8pt, line width=0.7pt, color=rivalcol},
  nep/.style={only marks, mark=*, mark size=1.8pt, color=rivalcol},
  seed/.style={only marks, mark=*, mark size=1.7pt, color=black!75, fill opacity=0.9, draw=white, line width=0.35pt},
  avg/.style={only marks, mark=|, mark size=5pt, line width=1.6pt, color=oursink},
  rowplot/.style={
    scale only axis,
    axis line style={draw=none}, tick style={draw=none},
    xmajorgrids, grid style={gridcol, line width=0.5pt},
    tick label style={font=\scriptsize}, label style={font=\scriptsize},
    yticklabel style={font=\scriptsize, anchor=east},
    clip=false,
  },
}

\makeatletter\let\tabinput\@@input
\makeatother 
\def\biasticks{0,-1,-2,-3,-4,-5,-6,-7,-8,-9}
\def\biaslabels{Qwen3,Llama-3,Sarvam-1,GPT-4o,Gemma 3,BLOOM,IndicBERT v2,HimalayaAI 64k,Yak v2 64k,\textbf{\sys-64k}}
\def\biasplots{%
\fill[rivalcol!35] (axis cs:0,-0.33) rectangle (axis cs:6.5215,0.33);
\node[anchor=west,font=\scriptsize,text=black,inner sep=2pt] at (axis cs:6.5215,0) {6.52\,{\color{black!45}(5.17$\times$)}};
\fill[rivalcol!35] (axis cs:0,-1.33) rectangle (axis cs:3.7532,-0.6699999999999999);
\node[anchor=west,font=\scriptsize,text=black,inner sep=2pt] at (axis cs:3.7532,-1) {3.75\,{\color{black!45}(3.03$\times$)}};
\fill[rivalcol!35] (axis cs:0,-2.33) rectangle (axis cs:2.5892,-1.67);
\node[anchor=west,font=\scriptsize,text=black,inner sep=2pt] at (axis cs:2.5892,-2) {2.59\,{\color{black!45}(1.80$\times$)}};
\fill[rivalcol!35] (axis cs:0,-3.33) rectangle (axis cs:2.3195,-2.67);
\node[anchor=west,font=\scriptsize,text=black,inner sep=2pt] at (axis cs:2.3195,-3) {2.32\,{\color{black!45}(1.89$\times$)}};
\fill[rivalcol!35] (axis cs:0,-4.33) rectangle (axis cs:2.2164,-3.67);
\node[anchor=west,font=\scriptsize,text=black,inner sep=2pt] at (axis cs:2.2164,-4) {2.22\,{\color{black!45}(1.79$\times$)}};
\fill[rivalcol!35] (axis cs:0,-5.33) rectangle (axis cs:1.7230,-4.67);
\node[anchor=west,font=\scriptsize,text=black,inner sep=2pt] at (axis cs:1.7230,-5) {1.72\,{\color{black!45}(1.38$\times$)}};
\fill[rivalcol!35] (axis cs:0,-6.33) rectangle (axis cs:1.5783,-5.67);
\node[anchor=west,font=\scriptsize,text=black,inner sep=2pt] at (axis cs:1.5783,-6) {1.58\,{\color{black!45}(1.28$\times$)}};
\fill[rivalcol!35] (axis cs:0,-7.33) rectangle (axis cs:1.4895,-6.67);
\node[anchor=west,font=\scriptsize,text=black,inner sep=2pt] at (axis cs:1.4895,-7) {1.49\,{\color{black!45}(1.14$\times$)}};
\fill[rivalcol!35] (axis cs:0,-8.33) rectangle (axis cs:1.4700,-7.67);
\node[anchor=west,font=\scriptsize,text=black,inner sep=2pt] at (axis cs:1.4700,-8) {1.47\,{\color{black!45}(1.04$\times$)}};
\fill[ourscol] (axis cs:0,-9.33) rectangle (axis cs:1.4508,-8.67);
\node[anchor=west,font=\scriptsize,text=oursink,inner sep=2pt] at (axis cs:1.4508,-9) {\textbf{1.45}\,{\color{black!45}(1.03$\times$)}};
}

\def\devaymin{-28.40}
\def\devaticks{-2.15,-3.15,-5.30,-6.30,-7.30,-8.30,-9.30,-10.30,-11.30,-13.45,-14.45,-15.45,-16.45,-17.45,-18.45,-19.45,-20.45,-22.60,-23.60,-24.60,-25.60,-26.60,-27.60}
\def\devalabels{\textbf{\sys-32k},Yak v1 32k,\textbf{\sys-64k},Yak v2 64k,Yak v1 64k,sidskarki-64k,HimalayaAI 64k,Sarvam-1,Arkios,\textbf{\sys-128k},Yak v2 128k,Yak v1 128k,HimalayaAI 128k,HimalayaAI 100k,Sarvam-M,Llama-3,Qwen3,\textbf{\sys-250k},IndicBERT v2,BLOOM,Gemma 3,Sarvam-30B,GPT-4o}
\def\devaplots{%
\fill[softgreen] (axis cs:1.3,-2.65) rectangle (axis cs:2.15,-1.65);
\fill[softgreen] (axis cs:1.3,-5.80) rectangle (axis cs:2.15,-4.80);
\fill[softgreen] (axis cs:1.3,-13.95) rectangle (axis cs:2.15,-12.95);
\fill[softgreen] (axis cs:1.3,-23.10) rectangle (axis cs:2.15,-22.10);
\node[anchor=east,font=\scriptsize\itshape,text=black!60,xshift=-3pt] at (axis cs:1.30,-1.15) {32k class};
\addplot[ours] coordinates {(1.6545,-2.15)};
\node[anchor=west,font=\scriptsize\bfseries,text=oursink] at (axis cs:2.170,-2.15) {1.65};
\addplot[gapo] coordinates {(1.6545,-3.15) (1.7394,-3.15)};
\addplot[rival] coordinates {(1.7394,-3.15)};
\node[anchor=west,font=\scriptsize] at (axis cs:2.170,-3.15) {1.74};
\node[anchor=west,font=\scriptsize,text=aheadcol] at (axis cs:2.320,-3.15) {+5.1\%};
\draw[oursink, densely dotted, line width=0.6pt] (axis cs:1.6545,-1.65) -- (axis cs:1.6545,-3.65);
\node[anchor=east,font=\scriptsize\itshape,text=black!60,xshift=-3pt] at (axis cs:1.30,-4.30) {64k class};
\addplot[ours] coordinates {(1.5186,-5.30)};
\node[anchor=west,font=\scriptsize\bfseries,text=oursink] at (axis cs:2.170,-5.30) {1.52};
\addplot[gapo] coordinates {(1.5186,-6.30) (1.5575,-6.30)};
\addplot[rival] coordinates {(1.5575,-6.30)};
\node[anchor=west,font=\scriptsize] at (axis cs:2.170,-6.30) {1.56};
\node[anchor=west,font=\scriptsize,text=aheadcol] at (axis cs:2.320,-6.30) {+2.6\%};
\addplot[gapo] coordinates {(1.5186,-7.30) (1.5757,-7.30)};
\addplot[rival] coordinates {(1.5757,-7.30)};
\node[anchor=west,font=\scriptsize] at (axis cs:2.170,-7.30) {1.58};
\node[anchor=west,font=\scriptsize,text=aheadcol] at (axis cs:2.320,-7.30) {+3.8\%};
\addplot[gapo] coordinates {(1.5186,-8.30) (1.7476,-8.30)};
\addplot[rival] coordinates {(1.7476,-8.30)};
\node[anchor=west,font=\scriptsize] at (axis cs:2.170,-8.30) {1.75};
\node[anchor=west,font=\scriptsize,text=aheadcol] at (axis cs:2.320,-8.30) {+15\%};
\addplot[gapo] coordinates {(1.5186,-9.30) (1.8545,-9.30)};
\addplot[rival] coordinates {(1.8545,-9.30)};
\node[anchor=west,font=\scriptsize] at (axis cs:2.170,-9.30) {1.85};
\node[anchor=west,font=\scriptsize,text=aheadcol] at (axis cs:2.320,-9.30) {+22\%};
\addplot[gapo] coordinates {(1.5186,-10.30) (1.9695,-10.30)};
\addplot[rival] coordinates {(1.9695,-10.30)};
\node[anchor=west,font=\scriptsize] at (axis cs:2.170,-10.30) {1.97};
\node[anchor=west,font=\scriptsize,text=aheadcol] at (axis cs:2.320,-10.30) {+30\%};
\addplot[gapo] coordinates {(1.5186,-11.30) (2.0424,-11.30)};
\addplot[rival] coordinates {(2.0424,-11.30)};
\node[anchor=west,font=\scriptsize] at (axis cs:2.170,-11.30) {2.04};
\node[anchor=west,font=\scriptsize,text=aheadcol] at (axis cs:2.320,-11.30) {+34\%};
\draw[oursink, densely dotted, line width=0.6pt] (axis cs:1.5186,-4.80) -- (axis cs:1.5186,-11.80);
\node[anchor=east,font=\scriptsize\itshape,text=black!60,xshift=-3pt] at (axis cs:1.30,-12.45) {128k class};
\addplot[ours] coordinates {(1.4316,-13.45)};
\node[anchor=west,font=\scriptsize\bfseries,text=oursink] at (axis cs:2.170,-13.45) {1.43};
\addplot[gapo] coordinates {(1.4316,-14.45) (1.4548,-14.45)};
\addplot[rival] coordinates {(1.4548,-14.45)};
\node[anchor=west,font=\scriptsize] at (axis cs:2.170,-14.45) {1.45};
\node[anchor=west,font=\scriptsize,text=aheadcol] at (axis cs:2.320,-14.45) {+1.6\%};
\addplot[gapo] coordinates {(1.4316,-15.45) (1.4708,-15.45)};
\addplot[rival] coordinates {(1.4708,-15.45)};
\node[anchor=west,font=\scriptsize] at (axis cs:2.170,-15.45) {1.47};
\node[anchor=west,font=\scriptsize,text=aheadcol] at (axis cs:2.320,-15.45) {+2.7\%};
\addplot[gapo] coordinates {(1.4316,-16.45) (1.7455,-16.45)};
\addplot[rival] coordinates {(1.7455,-16.45)};
\node[anchor=west,font=\scriptsize] at (axis cs:2.170,-16.45) {1.75};
\node[anchor=west,font=\scriptsize,text=aheadcol] at (axis cs:2.320,-16.45) {+22\%};
\addplot[gapo] coordinates {(1.4316,-17.45) (1.7780,-17.45)};
\addplot[rival] coordinates {(1.7780,-17.45)};
\node[anchor=west,font=\scriptsize] at (axis cs:2.170,-17.45) {1.78};
\node[anchor=west,font=\scriptsize,text=aheadcol] at (axis cs:2.320,-17.45) {+24\%};
\addplot[gapo] coordinates {(1.4316,-18.45) (2.1200,-18.45)};
\addplot[offmark] coordinates {(2.120,-18.45)};
\node[anchor=west,font=\scriptsize] at (axis cs:2.170,-18.45) {2.60};
\node[anchor=west,font=\scriptsize,text=aheadcol] at (axis cs:2.320,-18.45) {+81\%};
\addplot[gapo] coordinates {(1.4316,-19.45) (2.1200,-19.45)};
\addplot[offmark] coordinates {(2.120,-19.45)};
\node[anchor=west,font=\scriptsize] at (axis cs:2.170,-19.45) {3.11};
\node[anchor=west,font=\scriptsize,text=aheadcol] at (axis cs:2.320,-19.45) {+117\%};
\addplot[gapo] coordinates {(1.4316,-20.45) (2.1200,-20.45)};
\addplot[offmark] coordinates {(2.120,-20.45)};
\node[anchor=west,font=\scriptsize] at (axis cs:2.170,-20.45) {5.35};
\node[anchor=west,font=\scriptsize,text=aheadcol] at (axis cs:2.320,-20.45) {+274\%};
\draw[oursink, densely dotted, line width=0.6pt] (axis cs:1.4316,-12.95) -- (axis cs:1.4316,-20.95);
\node[anchor=east,font=\scriptsize\itshape,text=black!60,xshift=-3pt] at (axis cs:1.30,-21.60) {250k class};
\addplot[ours] coordinates {(1.3765,-22.60)};
\node[anchor=west,font=\scriptsize\bfseries,text=oursink] at (axis cs:2.170,-22.60) {1.38};
\addplot[gapo] coordinates {(1.3765,-23.60) (1.4981,-23.60)};
\addplot[rival] coordinates {(1.4981,-23.60)};
\node[anchor=west,font=\scriptsize] at (axis cs:2.170,-23.60) {1.50};
\node[anchor=west,font=\scriptsize,text=aheadcol] at (axis cs:2.320,-23.60) {+8.8\%};
\addplot[gapo] coordinates {(1.3765,-24.60) (1.7452,-24.60)};
\addplot[rival] coordinates {(1.7452,-24.60)};
\node[anchor=west,font=\scriptsize] at (axis cs:2.170,-24.60) {1.75};
\node[anchor=west,font=\scriptsize,text=aheadcol] at (axis cs:2.320,-24.60) {+27\%};
\addplot[gapo] coordinates {(1.3765,-25.60) (1.8669,-25.60)};
\addplot[rival] coordinates {(1.8669,-25.60)};
\node[anchor=west,font=\scriptsize] at (axis cs:2.170,-25.60) {1.87};
\node[anchor=west,font=\scriptsize,text=aheadcol] at (axis cs:2.320,-25.60) {+36\%};
\addplot[gapo] coordinates {(1.3765,-26.60) (1.8669,-26.60)};
\addplot[rival] coordinates {(1.8669,-26.60)};
\node[anchor=west,font=\scriptsize] at (axis cs:2.170,-26.60) {1.87};
\node[anchor=west,font=\scriptsize,text=aheadcol] at (axis cs:2.320,-26.60) {+36\%};
\addplot[gapo] coordinates {(1.3765,-27.60) (2.0993,-27.60)};
\addplot[rival] coordinates {(2.0993,-27.60)};
\node[anchor=west,font=\scriptsize] at (axis cs:2.170,-27.60) {2.10};
\node[anchor=west,font=\scriptsize,text=aheadcol] at (axis cs:2.320,-27.60) {+53\%};
\draw[oursink, densely dotted, line width=0.6pt] (axis cs:1.3765,-22.10) -- (axis cs:1.3765,-28.10);
}

\def\ptsBa{(-0.4598,4) (-0.4922,4) (-0.2944,4)}

\def\symBa{\win}
\def\ptsBb{(-0.2744,3) (-0.3717,3) (-0.2256,3)}

\def\symBb{\win}
\def\ptsBc{(-0.5113,2) (-0.4887,2) (-0.4429,2)}

\def\symBc{\win}
\def\ptsBd{(-0.3054,1) (-0.4794,1) (-0.6350,1)}

\def\symBd{\win}
\def\ptsEa{(-0.1969,4) (-0.7765,4) (-0.2320,4)}

\def\symEa{\win}
\def\ptsEb{(-0.2101,3) (-1.0773,3) (-0.7434,3)}

\def\symEb{\win}
\def\ptsEc{(-0.1000,2) (-0.6030,2) (-0.1734,2)}

\def\symEc{\win}
\def\ptsEd{(-0.2584,1) (-1.1379,1) (-0.6165,1)}

\def\symEd{\win}
\def\ptsCa{(-4.0542,4) (-4.1017,4) (-3.9245,4)}

\def\symCa{\win}
\def\ptsCb{(-4.2350,3) (-4.3291,3) (-4.1646,3)}

\def\symCb{\win}
\def\ptsCc{(-1.8948,2) (-1.8670,2) (-1.7783,2)}

\def\symCc{\win}
\def\ptsCd{(-1.7763,1) (-2.2793,1) (-1.6481,1)}

\def\symCd{\win}
\def\ptsDa{(0.3597,4) (-0.1305,4) (0.2528,4)}

\def\symDa{\tie}
\def\ptsDb{(1.0603,3) (0.3417,3) (0.9905,3)}

\def\symDb{\lose}
\def\ptsDc{(0.0277,2) (-0.5824,2) (-0.2282,2)}

\def\symDc{\tie}
\def\ptsDd{(0.5447,1) (-0.1396,1) (0.3438,1)}

\def\symDd{\tie}
\def\barsB{\fill[ourscol!60] (axis cs:0,3.73) rectangle (axis cs:-0.4155,4.27); \fill[ourscol!60] (axis cs:0,2.73) rectangle (axis cs:-0.2906,3.27); \fill[ourscol!60] (axis cs:0,1.73) rectangle (axis cs:-0.4810,2.27); \fill[ourscol!60] (axis cs:0,0.73) rectangle (axis cs:-0.4733,1.27);}
\def\barsE{\fill[ourscol!60] (axis cs:0,3.73) rectangle (axis cs:-0.4018,4.27); \fill[ourscol!60] (axis cs:0,2.73) rectangle (axis cs:-0.6769,3.27); \fill[ourscol!60] (axis cs:0,1.73) rectangle (axis cs:-0.2921,2.27); \fill[ourscol!60] (axis cs:0,0.73) rectangle (axis cs:-0.6709,1.27);}
\def\barsC{\fill[ourscol!60] (axis cs:0,3.73) rectangle (axis cs:-4.0268,4.27); \fill[ourscol!60] (axis cs:0,2.73) rectangle (axis cs:-4.2429,3.27); \fill[ourscol!60] (axis cs:0,1.73) rectangle (axis cs:-1.8467,2.27); \fill[ourscol!60] (axis cs:0,0.73) rectangle (axis cs:-1.9012,1.27);}
\def\barsD{\fill[rivalcol!45] (axis cs:0,3.73) rectangle (axis cs:0.1606,4.27); \fill[aheadcol!60] (axis cs:0,2.73) rectangle (axis cs:0.7975,3.27); \fill[rivalcol!45] (axis cs:0,1.73) rectangle (axis cs:-0.2610,2.27); \fill[rivalcol!45] (axis cs:0,0.73) rectangle (axis cs:0.2496,1.27);}

\title{Fewer Tokens Are Not Enough: A Devanagari Tokenizer with Protected Letter Units, Tested at the Model Level}

\ifreview
\author{Anonymous ACL submission}
\else
\author{Suryodaya Bikram Shahi \\
  Ancoda Labs \\
  Kathmandu, Nepal}
\fi

\begin{document}
\maketitle

\begin{abstract}
Tokenizers are usually judged by how few tokens they need.
We test whether that predicts model quality for Devanagari languages.
We build \sys{}, a lossless byte-level BPE tokenizer that keeps frequent Devanagari letter units intact inside an ordinary merge table.
In each of four vocabulary-size classes it needs the fewest tokens per word on Devanagari text of the 20 tokenizers we compare, though it loses English at 32k to 128k.
We then train 59M-parameter language models that differ only in the tokenizer, three seeds each, under a pre-registered decision rule.
Our main finding is that tokens per word on test text, the usual measure, did not predict model quality.
A Nepali-only tokenizer needs 6\% fewer Nepali tokens, yet \sys{}'s model has 4\% lower bits per byte. A plain BPE tokenizer trained on the same text as \sys{} needs more Nepali tokens, yet gives an equally good model. And \sys{}'s small lead over two Yak tokenizers on held-out text from its own sources disappears on FLORES+.
On our held-out set, the best models came from the two tokenizers trained on text like the models' own; our design for keeping letters intact added nothing to bits per byte.
\sys{}'s models are worse on text with joiners; removing synthetic joiner text from its training helps with ZWJ but not ZWNJ, which it hurts on FLORES+.
\end{abstract}

\section{Introduction}

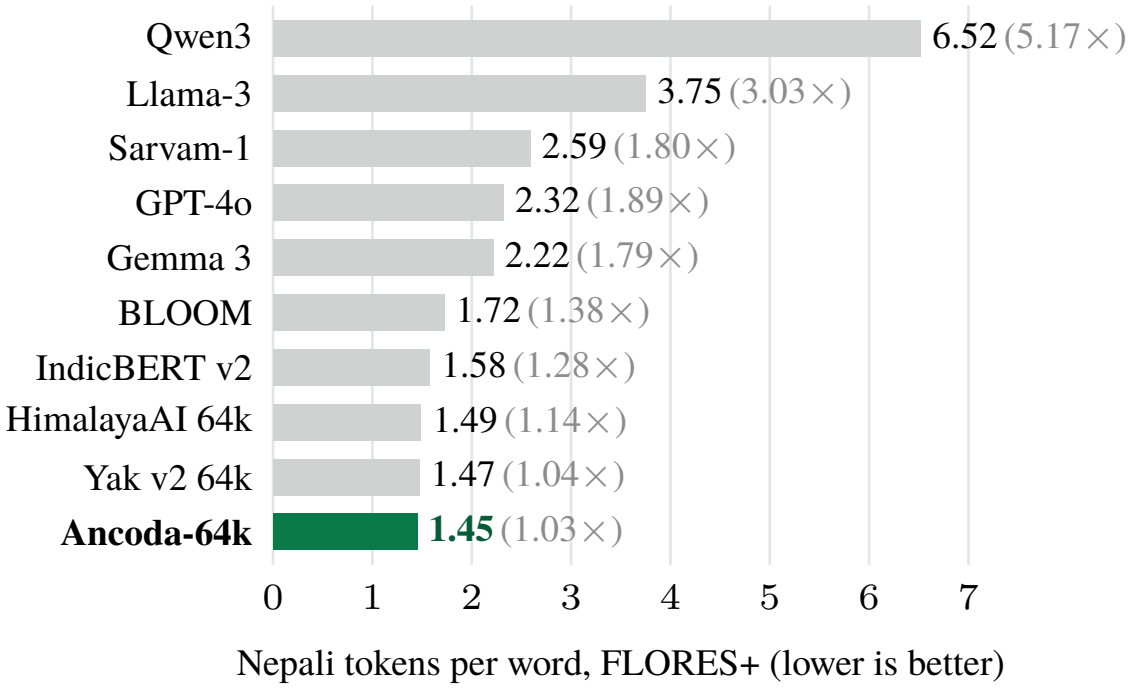
\begin{figure}[t]
\centering
\begin{tikzpicture}
\begin{axis}[rowplot, width=4.6cm, height=3.7cm,
  xmin=0, xmax=7, xtick={0,1,2,3,4,5,6,7}, axis x line*=bottom,
  ymin=-9.6, ymax=0.6,
  ytick/.expand once=\biasticks, yticklabels/.expand once=\biaslabels,
  xlabel={Nepali tokens per word, FLORES+ (lower is better)},
]
\biasplots
\end{axis}
\end{tikzpicture}
\caption{Nepali tokens per word on FLORES+; in brackets, the ratio to English. Of these, \sys{} needs the fewest, almost no more than for English; Nepali-only tokenizers such as sidskarki need fewer (1.37, \S\ref{sec:tok-eval}).}
\label{fig:bias}
\end{figure}

A language model reads text as tokens, and it pays for every token in compute, in context length and, for commercial systems, in price.
Tokenizers trained on English-heavy data spend most of their vocabulary on English, so the same sentence costs far more tokens in other languages \citep{petrov-etal-2023-language,ahia-etal-2023-languages}.
Devanagari, the script of Nepali, Hindi, Marathi, Sanskrit and many smaller languages, is hit hard.
On FLORES+ the Qwen3 tokenizer uses 6.5 tokens per Nepali word and 1.3 per English word (Figure~\ref{fig:bias}).

The problem is not only the count.
Devanagari writes a vowel after a consonant as a dependent sign attached to that consonant.
Many tokenizers place a token boundary between the two, so the model sees a vowel sign with no letter to carry it.
More than half of the tokens Llama-3 produces for Nepali begin with such a detached mark (\S\ref{sec:integrity}).

Recent tokenizers for Nepali reduce the count sharply \citep{ampixa-2026-yak,regmi-etal-2026-vowel,sidskarki-2026-nepali}, and other work keeps Indic letters intact through grapheme-level or rule-based pipelines \citep{velayuthan-sarveswaran-2025-egalitarian,darshana-2026-wwho}.
Whether either property gives a better language model is less clear, since compression and model quality can diverge \citep{schmidt-etal-2024-tokenization,ali-etal-2024-tokenizer}.
We ask this directly for Devanagari, in three steps.

\begin{itemize}
\setlength\itemsep{0pt}
\item \textbf{A tokenizer with an integrity guarantee.} \sys{} is lossless byte-level BPE. Frequent Devanagari letter units are placed in an ordinary merge table so that no token boundary can fall inside them, and the files load unchanged in Hugging Face and tiktoken (\S\ref{sec:method}). We build it at four sizes, 32k to 250k.
\item \textbf{A tokenizer-level evaluation that reports every loss.} We compare against 20 tokenizers on FLORES+, two further Nepali sets and a sealed held-out set that was never used to choose a configuration (\S\ref{sec:tok-eval}).
\item \textbf{A pre-registered model-level test.} We train small language models that differ only in the tokenizer, including a plain-BPE control trained on the same text, and compare bits per byte at equal tokens and at equal text read (\S\ref{sec:model}).
\end{itemize}

Our main finding is that the usual measure, tokens per word on test text, did not predict model quality, and neither did intact letters.
A Nepali-only tokenizer needs 6\% fewer tokens on held-out Nepali, yet on that text the \sys{} model's bits per byte are 4.0\% lower, and still 1.8\% lower at equal text read.
Plain BPE trained on the same text as \sys{}, with no protected units, gives models as good as \sys's.
And \sys's lead over Yak, clear on held-out text from its own sources, disappears on FLORES+.
On our held-out set, the best models came from the two tokenizers trained on text like the models' own (\S\ref{sec:discussion}).

\section{Background and Related Work}
\label{sec:background}

\paragraph{Devanagari.}
Devanagari is an abugida.
A consonant letter carries an inherent vowel; a dependent vowel sign replaces it (\dev{क} + \dev{ू} = \dev{कू}); a virama removes it and joins consonants into a conjunct (\dev{स्} + \dev{क} = \dev{स्क}).
Vowel signs, the virama and nasalization marks are combining marks and never stand alone in correct text.
Two invisible characters, the zero-width joiner (ZWJ) and non-joiner (ZWNJ), choose between ways of drawing a conjunct, so the same word can be stored as different byte strings.

\begin{figure*}[t]
\centering
\setlength{\fboxsep}{2pt}\newcommand{\tk}[2][softgrey]{\colorbox{#1}{\rule[-0.9mm]{0pt}{4.1mm}\dev{#2}}}
\newcommand{\bad}[1]{\tk[softorange]{#1}}
\newcommand{\good}[1]{\tk[softgreen]{#1}}
\begin{tikzpicture}[font=\small, >={Stealth[length=4pt]}]
\node[anchor=west, font=\small\bfseries] at (0,0) {(a) One sentence, two tokenizers};
\node[anchor=west] at (0,-0.62) {\dev{नमस्ते, तपाईंलाई कस्तो छ?}\quad{\footnotesize\itshape ``Hello, how are you?''}};
\node[anchor=west, text width=2.0cm, font=\footnotesize, align=left] at (0,-1.42) {Llama-3\\17 tokens};
\node[anchor=west] at (2.0,-1.42) {\tk{न}\,\tk{म}\,\tk{स}\,\bad{्त}\,\bad{े,}\,\tk{त}\,\tk{प}\,\bad{ाई}\,\bad{ं}\,\tk{ल}\,\bad{ाई}\,\tk{क}\,\tk{स}\,\bad{्त}\,\bad{ो}\,\tk{छ}\,\tk{?}};
\node[anchor=west, text width=2.0cm, font=\footnotesize, align=left] at (0,-2.36) {\textbf{\sys-64k}\\6 tokens};
\node[anchor=west] at (2.0,-2.36) {\good{नमस्ते}\,\good{,}\,\good{तपाईंलाई}\,\good{कस्तो}\,\good{छ}\,\good{?}};
\node[anchor=west, font=\footnotesize, text=black!70] at (9.0,-2.36) {\colorbox{softorange}{\rule{0pt}{1.6mm}\hspace{1.6mm}}~begins with a detached mark};
\node[anchor=west, font=\small\bfseries] at (0,-3.35) {(b) How \sys{} builds a word};
\def\ya{-4.05}\def\yb{-4.85}\def\yc{-5.65}\def\yd{-6.45}
\node[anchor=west, font=\footnotesize] at (0,\ya) {Bytes};
\node[anchor=west, font=\footnotesize\ttfamily] at (2.0,\ya) {E0 A4 B8\,\textbar\,E0 A5 8D\,\textbar\,\dots};
\node[anchor=west, font=\footnotesize] at (0,\yb) {Block 0};
\node[anchor=west] at (2.0,\yb) {\tk{स}\,\tk{्}\,\tk{क}\,\tk{ू}\,\tk{ल}};
\node[anchor=west, font=\footnotesize, text=black!70] at (4.3,\yb) {whole characters};
\node[anchor=west, font=\footnotesize] at (0,\yc) {Block 1};
\node[anchor=west] at (2.0,\yc) {\good{स्}\,\good{कू}\,\good{ल}};
\node[anchor=west, font=\footnotesize, text=black!70] at (4.3,\yc) {protected units};
\node[anchor=west, font=\footnotesize] at (0,\yd) {Block 2};
\node[anchor=west] at (2.0,\yd) {\good{स्कूल}};
\node[anchor=west, font=\footnotesize, text=black!70] at (4.3,\yd) {learned merges join whole units};
\foreach \a/\b in {\ya/\yb,\yb/\yc,\yc/\yd}{\draw[->, black!55] (2.35,\a-0.24) -- (2.35,\b+0.29);}
\node[anchor=west, font=\small\bfseries] at (9.0,-3.35) {(c) The 65,536 IDs of \sys-64k};
\def\vy{-4.75}
\node[draw=white, fill=softgrey, minimum height=6.5mm, minimum width=0.85cm, anchor=west, inner sep=0pt] (v1) at (9.0,\vy) {};
\node[draw=white, fill=softgreen, minimum height=6.5mm, minimum width=0.95cm, anchor=west, inner sep=0pt] (v2) at (v1.east) {};
\node[draw=white, fill=softgreen, minimum height=6.5mm, minimum width=0.95cm, anchor=west, inner sep=0pt] (v3) at (v2.east) {};
\node[draw=white, fill=ourscol!50, minimum height=6.5mm, minimum width=2.0cm, anchor=west, inner sep=0pt, font=\scriptsize] (v4) at (v3.east) {Devanagari};
\node[draw=white, fill=rivalcol!40, minimum height=6.5mm, minimum width=1.05cm, anchor=west, inner sep=0pt, font=\scriptsize] (v5) at (v4.east) {other};
\node[draw=white, fill=softgrey, minimum height=6.5mm, minimum width=1.05cm, anchor=west, inner sep=0pt] (v6) at (v5.east) {};
\foreach \n/\t/\c in {v1/bytes/256, v2/Block 0/133, v3/Block 1/{1,966}, v4/Block 2/{45,901}, v5/Block 2/{16,256}, v6/reserved/{1,024}}{
  \node[font=\scriptsize, anchor=north, align=center, inner sep=1pt] at ([yshift=-2pt]\n.south) {\t\\\c};}
\draw[black!55] ([yshift=4pt]v2.north west) -- node[above, font=\scriptsize, yshift=0.5pt] {Devanagari budget $B_d$ = 48,000} ([yshift=4pt]v4.north east);
\draw[black!55] ([yshift=2pt]v2.north west) -- ([yshift=6pt]v2.north west) ([yshift=2pt]v4.north east) -- ([yshift=6pt]v4.north east);
\node[anchor=north west, font=\footnotesize, text=black!70, text width=6.6cm, align=left] at (9.0,-5.95) {ID order is merge priority. Blocks 0 and 1 rank below every learned merge, so they are applied first. Widths are not to scale.};
\end{tikzpicture}
\caption{(a) Real tokenizer output for a Nepali sentence (leading spaces not shown). Llama-3 cuts the sentence into 17 pieces, seven of which begin with a combining mark; the dotted circle is how a font draws a mark with no letter. (b) \sys{} assembles bytes into characters, then into protected units, before any learned merge is applied. (c) The resulting vocabulary layout.}
\label{fig:pipeline}
\end{figure*}
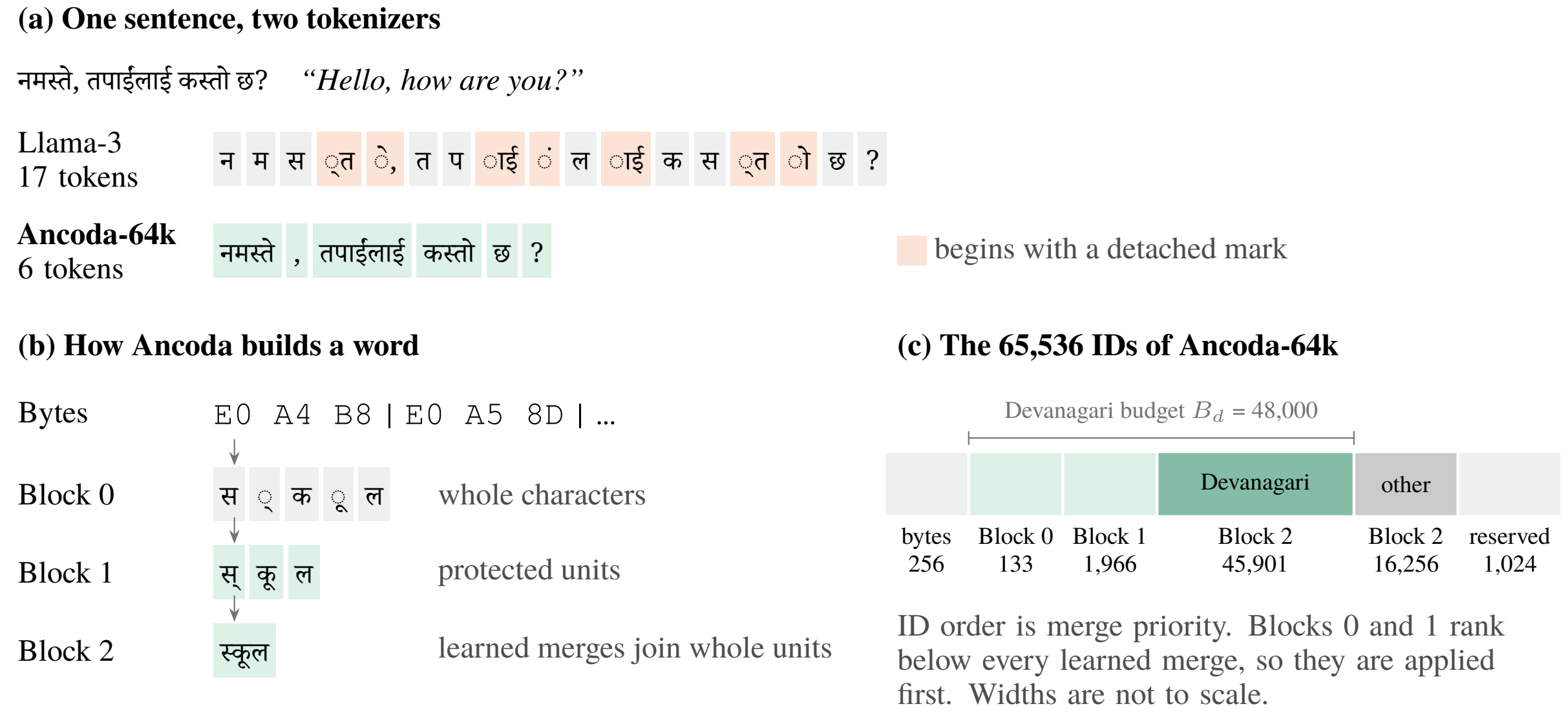

\paragraph{Where the bias comes from.}
Byte-pair encoding \citep{gage-1994-new,sennrich-etal-2016-neural} merges the most frequent adjacent pairs in its training text.
Three properties of common tokenizers work against Devanagari.
\emph{(i) Vocabulary allocation.} If the training text is mostly English, few merges are spent on Devanagari, and its words fall back to single characters or bytes.
\emph{(ii) Pre-tokenization.} The word pattern inherited from GPT-2 \citep{radford-etal-2019-language} matches letters only. A vowel sign is a mark, so words are cut at every sign before any merge is learned; \citet{regmi-etal-2026-vowel} show this puts a floor on fertility for 17 languages written in abugida scripts.
\emph{(iii) Unit integrity.} Even with a suitable pattern, BPE is free to learn tokens that begin with a combining mark.
Figure~\ref{fig:pipeline}a shows the result on one sentence.
Separately, tokenizers that normalize text or collapse whitespace, as SentencePiece \citep{kudo-richardson-2018-sentencepiece} does by default, cannot reproduce their input exactly.

\paragraph{Tokenizers for Nepali and Indic languages.}
Yak \citep{ampixa-2026-yak} is a lossless byte-level BPE family for Nepali and the languages of Nepal; its second version reduces mark-initial tokens but does not guarantee their absence, and its published evaluation reports tokenizer-level metrics only.
Arkios \citep{regmi-etal-2026-arkios} is a bilingual English--Nepali model with a Devanagari-aware tokenizer.
The sidskarki tokenizer \citep{sidskarki-2026-nepali} is a Nepali-only SentencePiece BPE model.
IndicBERT~v2 \citep{doddapaneni-etal-2023-towards} and Sarvam-1 \citep{sarvam-2024-sarvam1} target Indian languages.
Grapheme Pair Encoding \citep{velayuthan-sarveswaran-2025-egalitarian} merges grapheme clusters instead of bytes; WWHO \citep{darshana-2026-wwho} guarantees that Sinhala and Devanagari syllables are never split, through a separate rule-based layer; \citet{kapila-bagavathy-2026-type} make tokens respect Brahmic orthographic boundaries; MorphTok \citep{brahma-etal-2025-morphtok} keeps dependent vowels from forming tokens on their own; and SCRIPT-BPE \citep{land-arnett-2025-script} constrains byte-level merges to whole characters.
\sys{} instead enforces its units inside an ordinary byte-level BPE merge table, so the tokenizer needs no extra layer; to our knowledge no earlier tokenizer gives this guarantee in that format.

\paragraph{Token counts and model quality.}
\citet{goldman-etal-2024-unpacking} find that compression correlates with downstream performance, while \citet{schmidt-etal-2024-tokenization} show that better compression does not by itself give better models, and \citet{ali-etal-2024-tokenizer} find that tokenizer choice affects both downstream performance and training cost.
For Nepali, \citet{regmi-etal-2026-vowel} compare models that differ only in pre-tokenization, at equal tokens and at equal text read; \citet{shrestha-pradhan-2026-preserving} find that morphology-guided pre-tokenization lowers bits per byte by about 1\% against plain BPE on identical text; and \citet{chaudhary-2026-merge} test a pre-tokenizer repair in continued pretraining.
We add a pre-registered \citep{van-miltenburg-etal-2021-preregistering}, three-seed, from-scratch comparison of complete tokenizers, with a plain-BPE control trained on the same text.

\section{The \sys{} Tokenizer}
\label{sec:method}

A combining mark never stands alone in correct text, yet a tokenizer free to cut anywhere emits tokens that begin with one: seven of Llama-3's 17 tokens in Figure~\ref{fig:pipeline}a.
\sys{} prevents this by design. It is ordinary byte-level BPE in which the first merges are fixed by rule and not learned.
Figure~\ref{fig:pipeline} (b, c) shows the construction; Appendix~\ref{app:design} gives the exact rules.

\paragraph{No normalization.}
Text is never changed before or after encoding.
Every byte string encodes, and decoding returns the input exactly, including whitespace and joiners.

\paragraph{Pre-tokenization.}
We start from the public \texttt{o200k} pattern \citep{openai-tiktoken} and make two edits: ZWJ and ZWNJ count as part of a word, and every digit is its own pre-token.
The pattern already treats combining marks as word characters, so vowel signs do not split words.

\paragraph{Protected units.}
We define a unit as an extended grapheme cluster under Unicode~16.0 \citep{unicode-16,uax29} with one override: every Devanagari letter starts a new unit.
A unit is therefore one letter followed by its marks: vowel signs, virama, nukta, nasalization and any joiner after a virama.
The conjunct \dev{क्ष} is two units, \dev{क्} and \dev{ष}; learned merges may join them later.
This unit is smaller than the traditional akshara, and we use the term \emph{protected unit} to avoid confusion.

\paragraph{Ranked blocks.}
Token IDs are also merge priorities.
After the 256 bytes come 133 \emph{Block~0} tokens: the 128 Devanagari code points, the two joiners and three byte prefixes needed to build them.
\emph{Block~1} holds the most frequent multi-character units, added in frequency order until a cap of 3\% of the vocabulary is reached.
\emph{Block~2} holds the learned merges.
Encoding always applies the lowest-ranked available merge first.
Since every Block~0 and Block~1 merge ranks below every learned merge, a covered unit is fully assembled before any learned merge can touch its parts.
This gives the guarantee: \emph{no token boundary falls strictly inside a covered unit} (proof sketch in Appendix~\ref{app:design}).
At 64k, Block~1's 1,966 merges build 1,954 units, covering 99.97\% of Devanagari unit occurrences in the inventory sample.

\paragraph{Merge bans.}
A learned merge is rejected if it would join part of one UTF-8 character to anything outside that character, or if the resulting token would begin with a combining mark or a joiner; similar constraints appear in \citet{land-arnett-2025-script} and \citet{brahma-etal-2025-morphtok}.
In an earlier ablation (previous snapshot, no script budget), the protected blocks and bans raised Nepali fertility over plain BPE by 0.004 and removed 2,869 boundaries inside units.

\paragraph{Script-budgeted merges.}
A shared BPE run lets the training mix decide how many merges each script receives.
We make that an explicit parameter.
Pre-tokens are split into Devanagari and other; BPE is trained on each side; the two merge lists are then interleaved by pair frequency until the Devanagari side has filled its budget $B_d$.
We chose $B_d$ on the development set with a rule written in advance (Appendix~\ref{app:builds}).
The 64k build gives 48,000 of its 64,512 non-reserved IDs to Devanagari.

\paragraph{Joiner copy.}
One percent of the training text is Nepali text rewritten with a ZWJ, or a ZWNJ, after every virama that precedes a consonant, so that joiner spellings receive merges of their own.

\paragraph{Builds and data.}
We train on 5\,GB of text (10\,GB for the 250k build): 60\% Nepali, 16\% English, 8\% Hindi, 9.6\% other Devanagari languages, 4\% code and 2.4\% mathematics, drawn from FineWeb-2 \citep{penedo-etal-2025-fineweb2}, Sangraha \citep{khan-etal-2024-indicllmsuite}, IndicCorp~v2 \citep{doddapaneni-etal-2023-towards}, HPLT~v2 \citep{burchell-etal-2025-expanded}, the IRIIS Nepali corpus \citep{thapa-etal-2024-development}, FineWeb-Edu \citep{penedo-etal-2024-fineweb} and OpenWebMath \citep{paster-etal-2023-openwebmath}.
Wikipedia and every evaluation set are excluded.
We also build \sys-NE-64k from Nepali text alone, as a control for what a single-language vocabulary can reach.
The last 1,024 IDs are reserved for special tokens, and the Hugging Face and tiktoken exports produce identical IDs.

\section{Tokenizer-Level Evaluation}
\label{sec:tok-eval}

\subsection{Setup}

\paragraph{Tokenizers.}
We compare against 16 tokenizers in four size classes: Yak v1 and v2, sidskarki-64k, Arkios, Sarvam-1, Sarvam-M, Sarvam-30B, IndicBERT~v2, BLOOM \citep{bigscience-2022-bloom}, Llama-3 \citep{grattafiori-etal-2024-llama3}, Qwen2.5 and Qwen3 \citep{yang-etal-2025-qwen3} and Gemma~3 \citep{gemma-2025-gemma3}, and four measured later (\S\ref{sec:tok-results}).
Sources and licences are in Appendix~\ref{app:panel}.

\paragraph{Metric.}
Fertility is tokens divided by whitespace-separated words; lower is better.
Each sentence or document is encoded on its own and counts are summed.
Encoding a whole file at once penalizes SentencePiece models, which spend extra tokens at line breaks, so we do not use it for comparisons (Appendix~\ref{app:corrections}).

\paragraph{Data.}
The development sets are FLORES+ devtest \citep{nllb-2024-scaling,burchell-etal-2024-findings} in Nepali, Hindi, English and seven other Devanagari languages, the Nepali part of Aya \citep{singh-etal-2024-aya}, and a held-out Nepali split of FineWeb-2.
Configurations were chosen on FLORES+.
The \emph{sealed set} is 35,623 web documents in 15 language groups, labelled with GlotLID \citep{kargaran-etal-2023-glotlid}.
It was fixed before the final builds, deduplicated against the training pool with exact and MinHash matching \citep{broder-1997-resemblance}, and never used to choose anything.

\paragraph{Statistics.}
For each pair of tokenizers we compute a paired bootstrap 95\% interval on the fertility difference \citep{efron-tibshirani-1993-introduction,koehn-2004-statistical}, with 10,000 resamples over sentences or documents.
We call a result a win or a loss only if the interval excludes zero.
Running Yak's own evaluation script, which encodes each FLORES+ file as one string, we reproduce its 18 published values within 0.003; all our comparisons use per-sentence counts.
FLORES+ values were also recomputed by a second script that shares no code with the first; the two agree within 0.001 on every value checked.

\subsection{Results}
\label{sec:tok-results}

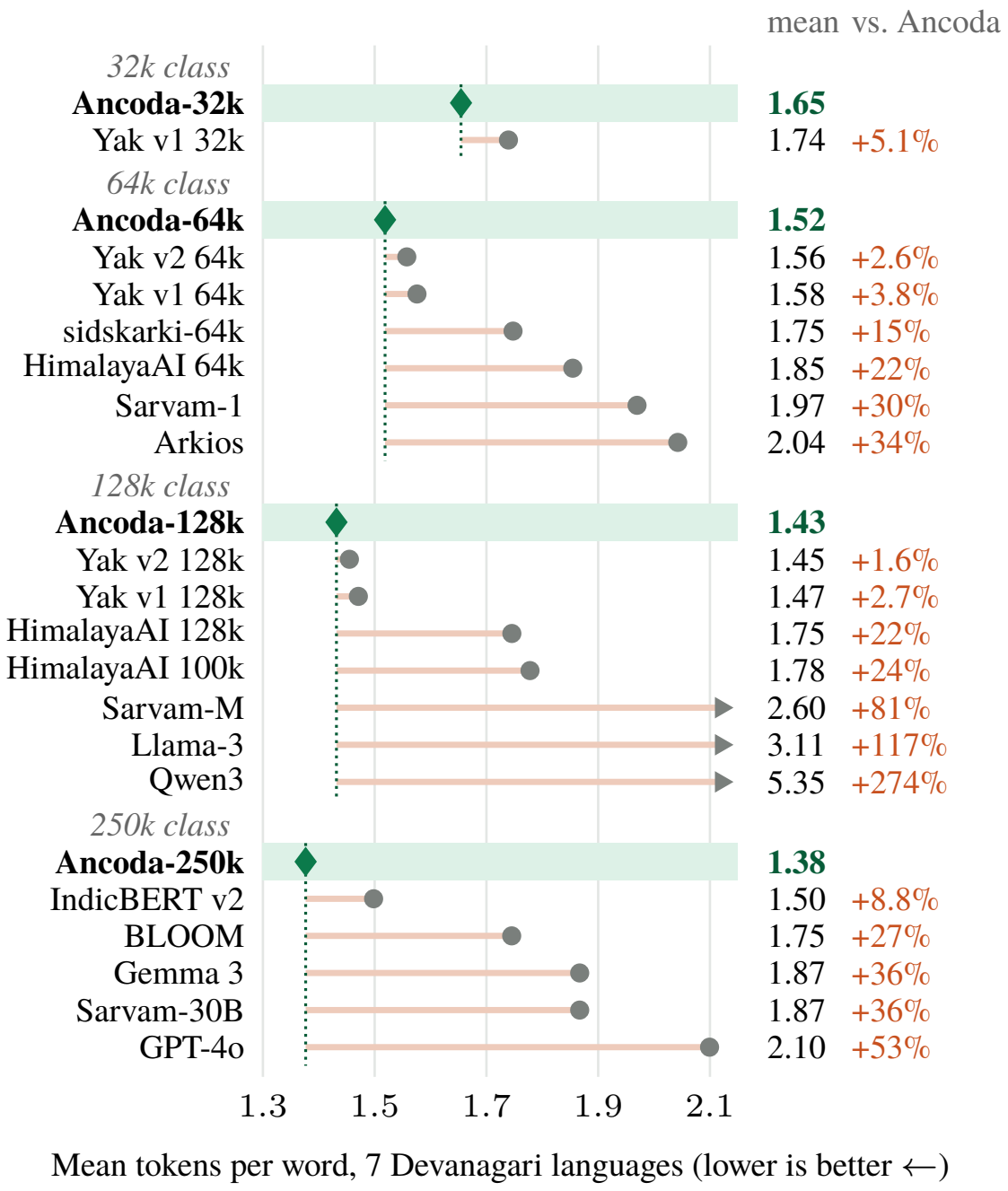
\begin{figure}[t]
\centering
\begin{tikzpicture}
\begin{axis}[rowplot, width=3.5cm, height=7.6cm,
  xmin=1.3, xmax=2.15, xtick={1.3,1.5,1.7,1.9,2.1},
  ymin=\devaymin, ymax=-0.6,
  ytick/.expand once=\devaticks, yticklabels/.expand once=\devalabels,
  xlabel={Mean tokens per word, 7 Devanagari languages (lower is better $\leftarrow$)},
]
\devaplots
\node[anchor=south west,font=\scriptsize,text=black!60] at (axis cs:2.17,-0.75) {mean};
\node[anchor=south west,font=\scriptsize,text=black!60] at (axis cs:2.32,-0.75) {vs.\ \sys};
\end{axis}
\end{tikzpicture}
\caption{Devanagari mean fertility on FLORES+ by vocabulary size class. \sys{} (green) is lowest in every class; the orange bar and percentage show how many more tokens each other tokenizer needs (triangles: beyond the axis); HimalayaAI 100k is placed in the 128k class. Every difference has a 95\% interval below zero (Appendix~\ref{app:tables}).}
\label{fig:deva}
\end{figure}

\paragraph{Devanagari average.}
\sys{} has the lowest mean fertility over Devanagari languages in every size class (Figure~\ref{fig:deva}).
All 32 comparisons, 16 tokenizers on two test sets, are wins. We later measured HimalayaAI at three sizes and GPT-4o's tokenizer; \sys{} beats all four on the FLORES+ and sealed Devanagari means. HimalayaAI \citep{himalaya-nd-tokenizer} is strong only on Nepali and English: close to \sys{} on Nepali at 64k (1.49 against 1.45) and better on English, but 22\% worse on the Devanagari average, not lossless, and costly with joiners (Table~\ref{tab:integrity}). GPT-4o's \texttt{o200k} needs 53\% more than \sys-250k.
At 64k the margin over the closest competitor, Yak~v2, is 0.039 tokens per word on FLORES+ and 0.151 on the sealed set, which includes smaller languages.

\begin{table}[t]
\centering
\small
\setlength{\tabcolsep}{4.5pt}
\begin{tabular}{lrrrr}
\toprule
 & \textbf{\sys} & \textbf{Yak v1} & \textbf{Yak v2} & \textbf{sidsk.} \\
\midrule
\tabinput gen/flores64.tex 
\bottomrule
\end{tabular}
\caption{Fertility at 64k on FLORES+ devtest, each sentence encoded separately (sidsk.: sidskarki-64k). Lowest value in bold. The Devanagari mean is over the first seven languages.}
\label{tab:flores64}
\end{table}

\paragraph{Per language.}
Table~\ref{tab:flores64} gives the 64k results.
Against Yak~v1, \sys-64k wins all nine Devanagari languages and loses English.
Against Yak~v2 it wins eight and loses Maithili by 0.004.
Against sidskarki it loses Nepali and wins everything else.
The Marathi gap to Yak and sidskarki is large partly because Marathi is in our training mix; Sarvam-1 is 0.033 lower than \sys-64k there.
At 128k, \sys{} loses Nepali to Yak~v1 by 0.0045 on FLORES+ and wins it by 0.0015 on the sealed set, and loses Maithili and Bhojpuri to Yak~v2 by 0.012 and 0.005; at 250k it ties IndicBERT~v2 on Hindi and English and loses Marathi.
All sizes are in Appendix~\ref{app:tables}.

\begin{table}[t]
\centering
\small
\setlength{\tabcolsep}{2.3pt}
\begin{tabular}{lrrrrr}
\toprule
 & \multicolumn{3}{c}{\textbf{Multilingual}} & \multicolumn{2}{c}{\textbf{Nepali-only}} \\
\cmidrule(lr){2-4}\cmidrule(lr){5-6}
\textbf{Test set} & \textbf{\sys} & \textbf{Yak v1} & \textbf{Yak v2} & \textbf{sidsk.} & \textbf{\sys-NE} \\
\midrule
FLORES+ & 1.451 & 1.457 & 1.470 & \textbf{1.370} & 1.405 \\
Aya & 1.441 & 1.446 & 1.455 & 1.407 & \textbf{1.396} \\
Web & 1.293 & 1.300 & 1.313 & \textbf{1.236} & 1.248 \\
Sealed & 1.308 & 1.316 & 1.329 & \textbf{1.232} & 1.263 \\
\bottomrule
\end{tabular}
\caption{Nepali fertility at 64k on four test sets (Web: held-out FineWeb-2; Sealed: 28,094 documents). Every interval against Yak excludes zero.}
\label{tab:nepali}
\end{table}

\paragraph{Nepali.}
On all four Nepali test sets \sys-64k is below both Yak builds (Table~\ref{tab:nepali}).
The margins over Yak~v1 are small, under 0.7\%.
The Nepali-only sidskarki tokenizer is 2.4\% to 5.8\% lower than \sys-64k.
The median Nepali word is one token for every tokenizer; the gain over Yak is in long words: 3.2\% of FLORES+ Nepali words need four or more \sys{} tokens, against 3.6\% for Yak~v1 (Appendix~\ref{app:tables}).
Our own Nepali-only control closes about 60\% of that gap on the sealed set (1.308 to 1.263), which indicates that most of it comes from sharing the vocabulary with other languages.
The cost of not sharing is large: on sealed text sidskarki needs 22\% more tokens than \sys-64k for Hindi (1.611 against 1.315) and 65\% more for English (2.426 against 1.471).

\paragraph{English, code and mathematics.}
English was held to a floor and not optimized.
\sys{} loses English to Yak~v1 at 32k, 64k and 128k (by 0.01 to 0.03 tokens per word), to English-centred tokenizers such as Llama-3, and to HimalayaAI (above).
On held-out code it uses 2.8\% more tokens than Yak~v1 at 32k and 2.1\% more at 64k, on mathematics 1.9\% and 1.2\% more, and at 128k it is level on both (Appendix~\ref{app:tables}).

\subsection{Integrity and robustness}
\label{sec:integrity}

\begin{table}[t]
\centering
\small
\setlength{\tabcolsep}{4pt}
\begin{tabular}{lrrr}
\toprule
 & \textbf{Mark-initial} & \multicolumn{2}{c}{\textbf{Joiner cost}} \\
\textbf{Tokenizer} & \textbf{tokens (\%)} & \textbf{ZWJ} & \textbf{ZWNJ} \\
\midrule
\textbf{\sys-64k} & \textbf{0.007} & \textbf{1.35} & \textbf{1.35} \\
Yak v2 64k & 0.156 & 1.50 & 1.69 \\
sidskarki-64k & 1.57\phantom{0} & 2.56 & 2.56 \\
HimalayaAI 64k & 2.51\phantom{0} & 2.44 & 2.44 \\
Yak v1 64k & 9.2\phantom{00} & 1.66 & 1.97 \\
Arkios & 15.1\phantom{00} & 2.21 & 2.21 \\
GPT-4o (o200k) & 25.7\phantom{00} & 1.53 & 1.56 \\
Llama-3 & 54.9\phantom{00} & 1.14 & 1.27 \\
\bottomrule
\end{tabular}
\caption{Integrity on FLORES+ Nepali, each sentence encoded separately. \emph{Mark-initial}: share of tokens that begin with a combining mark. \emph{Joiner cost}: tokens after inserting a joiner after every virama, divided by tokens before (1.00 is no extra cost). The ratios of Llama-3 and GPT-4o are low because they already split Nepali into many more tokens.}
\label{tab:integrity}
\end{table}

Across all five builds, on 10 million training lines (1 million for 32k) and every evaluation text, we found zero token boundaries inside a covered unit, zero multi-character vocabulary entries that begin with a mark or joiner, and zero round-trip failures.
The remaining mark-initial tokens in Table~\ref{tab:integrity} come from rare units outside Block~1, which can still be split: at 64k, 70\% of uncovered multi-character units are broken in a 1-million-line Devanagari sample.
The guarantee is about covered units, not about every letter.

\sys{} gives each of the 128 Devanagari code points its own token, as Yak does; sidskarki covers 102.
sidskarki reproduces 99.5\% of FLORES+ Nepali sentences and 80.3\% of sealed Nepali documents byte for byte; the byte-level tokenizers reproduce all of them.
With joiners inserted, \sys{} has the lowest token-count increase at every size among tokenizers efficient on Devanagari, except Sarvam-1's ZWJ cost at 64k (1.33 against 1.35); ones that split Nepali finely, such as Llama-3, have lower ratios.
With 10\% of vowel signs and sibilants misspelled, \sys{} has the lowest fertility of the 16 tokenizers at 32k, 128k and 250k; at 64k sidskarki is lower (1.454 against 1.533).

\section{Model-Level Test}
\label{sec:model}

The results above concern token counts.
We now ask whether they carry over to models.

\subsection{Design}

\paragraph{Pre-registration.}
The arms, data, model, metric and decision rule were committed to the repository before any full run.
Three amendments followed (Appendix~\ref{app:m9}). The first was made before any full run. The second (a plain-BPE control and two more Yak~v2 seeds) and the third (arm F, below) were registered after the core results and before their own runs.

\paragraph{Arms.}
(A)~\sys-64k, (B)~Yak~v1 64k and (C)~sidskarki-64k are the primary arms.
Yak~v1 is the closest multilingual competitor on Nepali; sidskarki has the lowest Nepali fertility.
The extension adds (D)~plain byte-level BPE trained on the same text and pre-tokenizer as \sys-64k, joiner copy included, without protected units, bans or a script budget, and (E)~Yak~v2 64k.
Every arm has three seeds.

\paragraph{Data.}
Every arm reads the same 7.19\,GB document stream (2.48M documents): 40\% Nepali, 15\% Hindi, 5\% other Devanagari, 35\% English and 5\% code, by bytes.
All sealed documents and all evaluation text are excluded, and the measured overlap is zero. The stream does share documents with \sys's own training text (Limitations).
Synthetic joiner text is not included.

\paragraph{Model and training.}
A Llama-style decoder \citep{touvron-etal-2023-llama} with 8 layers, hidden size 512, 8 heads, SwiGLU \citep{shazeer-2020-glu}, rotary positions \citep{su-etal-2024-roformer}, RMSNorm \citep{zhang-sennrich-2019-root}, tied embeddings and a 1,024-token context: 59.3M parameters (58.5M for sidskarki's slightly smaller vocabulary). The 25.7M non-embedding parameters are identical in every arm; only the embedding table differs.
Each run sees 1.0B tokens with AdamW \citep{loshchilov-hutter-2019-decoupled}; details are in Appendix~\ref{app:m9}.
A seed fixes both the initialization and the document order, which is shared across arms.

\paragraph{Metric.}
Perplexity per token is not comparable across vocabularies.
We report bits per byte, which does not depend on how the text is split into tokens \citep{mielke-etal-2019-kind}:
\begin{equation*}
\mathrm{BPB} = \frac{\sum_t -\ln p(x_t \mid x_{<t})}{\ln 2 \cdot \text{UTF-8 bytes of the original text}},
\end{equation*}
per language and never pooled.
Each document is scored on its own in windows of at most 1,023 tokens.
The end-of-text token is used only as context and is never scored.
As a check, a separate scoring script that shares no code with the pipeline rescored the first 300 sealed Nepali documents for one seed of each of arms A, B and C; it agrees with the pipeline within 0.00002 BPB on all three.

\paragraph{Two checkpoints.}
A tokenizer that needs fewer tokens lets a model read more text within the same token budget: in 1.0B tokens (seed~1) arm~A reads 6.63\,GB and arm~C 4.81\,GB, about 27\% less. These are the bytes of the documents the model saw; they are above the stream average because Nepali, with many bytes per token, comes early in the data order.
We therefore compare at \emph{equal tokens} (the final checkpoint) and at \emph{equal bytes}, where each arm is stopped once it has read as much text as arm~C reads in its full run (about step 5,400 of 7,630 for A and B).
At that point the learning rate of A and B is still roughly three times its final value, which works against them.

\paragraph{Decision rule.}
For a comparison, the paired difference in a seed is BPB(A) minus BPB(other).
We write ``A better'' only if all three differences are negative and the absolute mean exceeds the standard deviation across seeds.
The primary comparisons are sealed Nepali and the unweighted mean of the 11 sealed Devanagari groups (Deva-11), at both checkpoints.

\subsection{Primary results}

\begin{table*}[t]
\centering
\small
\setlength{\tabcolsep}{3.2pt}
\begin{tabular}{llr rr rr rr rr}
\toprule
 & & \textbf{A: \sys} & \multicolumn{2}{c}{\textbf{B: Yak v1}} & \multicolumn{2}{c}{\textbf{E: Yak v2}} & \multicolumn{2}{c}{\textbf{C: sidskarki}} & \multicolumn{2}{c}{\textbf{D: plain BPE}} \\
\cmidrule(lr){4-5}\cmidrule(lr){6-7}\cmidrule(lr){8-9}\cmidrule(lr){10-11}
\textbf{Checkpoint} & \textbf{Sealed text} & BPB & BPB & vs B & BPB & vs E & BPB & vs C & BPB & vs D \\
\midrule
\tabinput gen/m9_primary.tex 
\bottomrule
\end{tabular}
\caption{Model-level results: bits per byte on sealed held-out text, mean of 3 seeds, lower is better. ``vs X'' is (A$-$X)/X. \win{}~\sys{} better, \lose{}~\sys{} worse, \tie{}~no measurable difference, by the pre-registered rule (all three seeds on one side and the mean larger than the standard deviation). D and E are the registered extension.}
\label{tab:m9}
\end{table*}

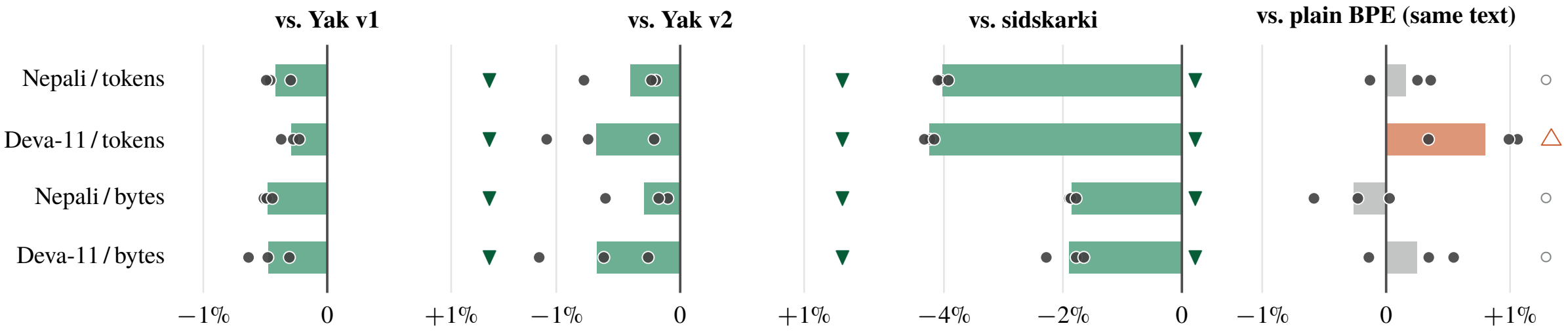
\begin{figure*}[t]
\centering
\begin{tikzpicture}
\begin{axis}[rowplot, name=pB,  width=3.0cm, height=2.5cm,
  xmin=-1.2, xmax=1.2, xtick={-1,0,1}, xticklabels={$-$1\%,0,$+$1\%},
  ymin=0.4, ymax=4.6, ytick={4,3,2,1}, yticklabels={Nepali\,/\,tokens, Deva-11\,/\,tokens, Nepali\,/\,bytes, Deva-11\,/\,bytes},
  title={\scriptsize\textbf{vs.\ Yak v1}}, title style={yshift=-5pt},
]
\barsB
\draw[black!70, line width=0.7pt] (axis cs:0,0.4) -- (axis cs:0,4.6);
\addplot[seed] coordinates {\ptsBa}; \addplot[seed] coordinates {\ptsBb};
\addplot[seed] coordinates {\ptsBc}; \addplot[seed] coordinates {\ptsBd};
\node[anchor=west,font=\scriptsize\bfseries,text=oursink,inner sep=1pt] at (axis cs:1.2,4) {\symBa};
\node[anchor=west,font=\scriptsize\bfseries,text=oursink,inner sep=1pt] at (axis cs:1.2,3) {\symBb};
\node[anchor=west,font=\scriptsize\bfseries,text=oursink,inner sep=1pt] at (axis cs:1.2,2) {\symBc};
\node[anchor=west,font=\scriptsize\bfseries,text=oursink,inner sep=1pt] at (axis cs:1.2,1) {\symBd};
\end{axis}
\begin{axis}[rowplot, name=pE, at={(pB.east)}, anchor=west, xshift=0.56cm,  width=3.0cm, height=2.5cm,
  xmin=-1.2, xmax=1.2, xtick={-1,0,1}, xticklabels={$-$1\%,0,$+$1\%},
  ymin=0.4, ymax=4.6, ytick={4,3,2,1}, yticklabels={},
  title={\scriptsize\textbf{vs.\ Yak v2}}, title style={yshift=-5pt},
]
\barsE
\draw[black!70, line width=0.7pt] (axis cs:0,0.4) -- (axis cs:0,4.6);
\addplot[seed] coordinates {\ptsEa}; \addplot[seed] coordinates {\ptsEb};
\addplot[seed] coordinates {\ptsEc}; \addplot[seed] coordinates {\ptsEd};
\node[anchor=west,font=\scriptsize\bfseries,text=oursink,inner sep=1pt] at (axis cs:1.2,4) {\symEa};
\node[anchor=west,font=\scriptsize\bfseries,text=oursink,inner sep=1pt] at (axis cs:1.2,3) {\symEb};
\node[anchor=west,font=\scriptsize\bfseries,text=oursink,inner sep=1pt] at (axis cs:1.2,2) {\symEc};
\node[anchor=west,font=\scriptsize\bfseries,text=oursink,inner sep=1pt] at (axis cs:1.2,1) {\symEd};
\end{axis}
\begin{axis}[rowplot, name=pC, at={(pE.east)}, anchor=west, xshift=0.56cm,  width=3.0cm, height=2.5cm,
  xmin=-5, xmax=0, xtick={-4,-2,0}, xticklabels={$-$4\%,$-$2\%,0},
  ymin=0.4, ymax=4.6, ytick={4,3,2,1}, yticklabels={},
  title={\scriptsize\textbf{vs.\ sidskarki}}, title style={yshift=-5pt},
]
\barsC
\draw[black!70, line width=0.7pt] (axis cs:0,0.4) -- (axis cs:0,4.6);
\addplot[seed] coordinates {\ptsCa}; \addplot[seed] coordinates {\ptsCb};
\addplot[seed] coordinates {\ptsCc}; \addplot[seed] coordinates {\ptsCd};
\node[anchor=west,font=\scriptsize\bfseries,text=oursink,inner sep=1pt] at (axis cs:0,4) {\symCa};
\node[anchor=west,font=\scriptsize\bfseries,text=oursink,inner sep=1pt] at (axis cs:0,3) {\symCb};
\node[anchor=west,font=\scriptsize\bfseries,text=oursink,inner sep=1pt] at (axis cs:0,2) {\symCc};
\node[anchor=west,font=\scriptsize\bfseries,text=oursink,inner sep=1pt] at (axis cs:0,1) {\symCd};
\end{axis}
\begin{axis}[rowplot, name=pD, at={(pC.east)}, anchor=west, xshift=0.56cm,  width=3.0cm, height=2.5cm,
  xmin=-1.2, xmax=1.2, xtick={-1,0,1}, xticklabels={$-$1\%,0,$+$1\%},
  ymin=0.4, ymax=4.6, ytick={4,3,2,1}, yticklabels={},
  title={\scriptsize\textbf{vs.\ plain BPE (same text)}}, title style={yshift=-5pt},
]
\barsD
\draw[black!70, line width=0.7pt] (axis cs:0,0.4) -- (axis cs:0,4.6);
\addplot[seed] coordinates {\ptsDa}; \addplot[seed] coordinates {\ptsDb};
\addplot[seed] coordinates {\ptsDc}; \addplot[seed] coordinates {\ptsDd};
\node[anchor=west,font=\scriptsize\bfseries,text=oursink,inner sep=1pt] at (axis cs:1.2,4) {\symDa};
\node[anchor=west,font=\scriptsize\bfseries,text=oursink,inner sep=1pt] at (axis cs:1.2,3) {\symDb};
\node[anchor=west,font=\scriptsize\bfseries,text=oursink,inner sep=1pt] at (axis cs:1.2,2) {\symDc};
\node[anchor=west,font=\scriptsize\bfseries,text=oursink,inner sep=1pt] at (axis cs:1.2,1) {\symDd};
\end{axis}
\end{tikzpicture}
\caption{Change in BPB, (A$-$X)/X. Bars: mean of three seeds; dots: seeds; mark: verdict. Green: \sys{} better; grey: no measurable difference; orange: the other model better. \sys{} is better than Yak~v1, Yak~v2 and sidskarki in all 36 seed comparisons; plain BPE is level except on Deva-11 at equal tokens.}
\label{fig:m9}
\end{figure*}

All eight primary comparisons against Yak~v1 and sidskarki come out as ``A better'' (Table~\ref{tab:m9}, Figure~\ref{fig:m9}).

\paragraph{Against Yak v1.}
The difference is small and consistent: 0.4\% lower BPB on Nepali at equal tokens and 0.5\% at equal bytes, with every seed on the same side.
The two tokenizers need almost the same number of tokens for the training stream (0.1\% apart), so the two models read almost the same text and differ only in how it is split.
On FLORES+, from another source and scored by sentence, the advantage disappears: Nepali is level, and Yak~v1 is 0.5--0.6\% better on the Devanagari mean, mostly from Sanskrit (Appendix~\ref{app:m9}).

\paragraph{Against sidskarki.}
On sealed Nepali the \sys{} model's BPB is 4.0\% lower than the sidskarki model's at equal tokens, and still 1.8\% lower when both have read the same amount of text.
This is the tokenizer with the lowest Nepali fertility in our comparison.
Its tokenizer does not reproduce every document exactly (80.3\% of sealed Nepali documents), which can leave its model less to predict; restricting the comparison to documents it reproduces exactly does not change the result (Appendix~\ref{app:m9}).
With a Nepali-only vocabulary, the model needs 43\% more tokens for the same mixed stream, and it models even Nepali worse.

\paragraph{Plain-BPE control and Yak v2.}
Against Yak~v2, \sys{} is better on all four primary comparisons: 0.4\% on Nepali and 0.7\% on Deva-11 at equal tokens, with the Nepali margins only narrowly meeting the rule.
Against plain BPE trained on the same text it is not better: the two are indistinguishable on Nepali at both checkpoints and on Deva-11 at equal bytes.
At equal tokens plain BPE is 0.8\% better on Deva-11, having read 3\% more text, and better on six of the 11 groups, against one (Newari) for \sys{}.
So \sys's advantage over the competitors comes from what it shares with this control, the tokenizer's training text and pre-tokenizer, not from its protected units, bans or script budget.

\subsection{Secondary results}

\begin{table}[t]
\centering
\small
\setlength{\tabcolsep}{4pt}
\begin{tabular}{lrrrcc}
\toprule
\textbf{Sealed Nepali} & \textbf{A} & \textbf{B} & \textbf{C} & \textbf{vs B} & \textbf{vs C} \\
\midrule
\tabinput gen/m9_perturb.tex 
\bottomrule
\end{tabular}
\caption{BPB on 2,000 sealed Nepali documents (the first 2,000 by document ID, all from FineWeb-2), clean and perturbed, at equal tokens, mean of 3 seeds. \win{}~A better, \lose{}~A worse, by the pre-registered rule.}
\label{tab:perturb}
\end{table}

\paragraph{By language.}
At equal tokens, \sys{} is better than sidskarki on all 11 sealed Devanagari groups and on English, code and mathematics.
Against Yak~v1 it is better on six groups (Nepali, Hindi, Marathi, Maithili, Newari, Chhattisgarhi), worse on four (Sanskrit, Angika, Awadhi, Konkani) and indistinguishable on Bhojpuri.
On English it shows no measurable difference, and on code and mathematics it is better (Appendix~\ref{app:m9}).

\paragraph{Misspelled text.}
With 10\% of eligible characters misspelled, \sys{} remains better than both competitors (Table~\ref{tab:perturb}).

\paragraph{Joiner text: a loss.}
With a joiner inserted after every virama, the \sys{} models are clearly worse than both competitors: BPB 1.05 against 0.95 for Yak~v1 with ZWJ, and 1.13 against 0.96 with ZWNJ.
We did not predict this.
A likely cause is that \sys{} puts a joiner into the same token as the letter before it.
Its 644 joiner-containing entries (1.0\% of the vocabulary), learned mostly from the synthetic copy, make up 22\% of its tokens on joiner text but occur only 49 times per million tokens in the training stream, so they are under-trained \citep{land-bartolo-2024-fishing}; in every seed they account for 69--76\% of the extra bits (Appendix~\ref{app:m9}).
Plain BPE, trained with the same copy (405 such entries), is no better on joiner text.
The pre-registered arm F rebuilt \sys-64k without the copy. On sealed text it largely closes the ZWJ gap (0.10 BPB better than A in every seed and at both checkpoints, close to Yak~v1) but does not change ZWNJ, so the prediction was only half met. On FLORES+ the ZWJ gain is about 0.01 BPB and F is worse on ZWNJ by 0.11, so the joiner copy is not the whole explanation. On ordinary text F and A do not differ measurably.

\section{Discussion}
\label{sec:discussion}

\paragraph{Fertility is a weak proxy.}
Three results point the same way.
The tokenizer with the fewest Nepali tokens gave the worst Nepali model; of the three primary arms, the tokenizer with the cheapest joiner handling gave the worst joiner model; and plain BPE, which needs 2.7\% more tokens than \sys{} on FLORES+ Nepali, gave an equally good Nepali model.
What did track model quality was how compactly each tokenizer encodes the models' own training text: 0.1464 tokens per byte for plain BPE, 0.1510 for \sys{}, 0.1511 for Yak~v1, 0.1534 for Yak~v2 and 0.2158 for sidskarki. On sealed Deva-11 the models rank in this order at both checkpoints; on FLORES+ only \sys{} and Yak~v1 swap at equal tokens, and more of the order changes at equal bytes. This is five tokenizers, and it does not explain the size of the gaps (\sys{} and Yak~v1 differ by 0.1\% in tokens, 0.3--0.5\% in sealed BPB).
A single-language vocabulary is cheap for its own language and costly for the rest of a mixed stream: sidskarki needs 43\% more tokens for it, so its model reads 27\% less text, yet the sealed Nepali gap remains at equal bytes (1.8\%) and on documents it reproduces exactly.

\paragraph{What the design buys.}
The protected units and bans guarantee intact letters. Against plain BPE, which also lacks the script budget, the design cost nothing measurable at equal text read and 0.8\% on Deva-11 at equal tokens, and gained nothing; we did not test tasks that need intact letters, such as spelling.

\paragraph{Recommendations at this scale.}
(1)~Use a Devanagari-efficient tokenizer; English-centred ones such as Qwen3 need up to five times as many tokens per word for Nepali as for English.
(2)~Avoid a single-language vocabulary in a model that also reads other languages; at equal tokens it gave worse models on every sealed language group.
(3)~Compare tokenizers by tokens per byte on the text the model will read, not only by benchmark fertility.
(4)~Test joiner handling at the model level: token counts did not predict it, and removing our joiner copy helped with ZWJ but not with ZWNJ.

\section{Conclusion}

\sys{} is a lossless tokenizer that never splits frequent Devanagari letter units and needs the fewest tokens on average for Devanagari at four sizes.
At 59M parameters its models beat those of three competitors on held-out text from its own sources, but on FLORES+ only sidskarki's, at equal tokens. Plain BPE trained on the same text does as well: the best models came from tokenizers trained on text like the models' own, not from fewer tokens or intact letters.
It is not the best for English or Nepali alone, and its joiner handling hurts its models.
Tokenizers should also be tested inside models.

\section*{Limitations}

\paragraph{Scale.}
The model-level test uses 59M-parameter models and 1B training tokens. The 0.4\% advantage over Yak~v1 may shrink, grow or vanish at larger scale.

\paragraph{Metric.}
Bits per byte measures next-token prediction. We ran no downstream task.

\paragraph{Attribution.}
The plain-BPE control separates the design from the training text and pre-tokenizer together; it does not separate these two, or the protected units, bans and script budget, from each other.

\paragraph{Domain match.}
The sealed set is disjoint from both \sys{}'s training text and the model-training stream, but those two overlap: 21\% of stream documents (16.5\% of its bytes; 4\% of its Nepali) are in the snapshot that \sys-64k and plain BPE were trained on. The competitors were trained on their own data, whose overlap with the stream we cannot measure. Part of \sys's advantage over them may come from this match; plain BPE shares it. FLORES+, from another source, supports this: there \sys{} is level with Yak~v1 and Yak~v2 on Nepali, behind Yak~v1 on the Devanagari mean, and behind sidskarki on it at equal bytes.

\paragraph{Seeds.}
Three seeds per arm give a consistent sign but a coarse estimate of variance. The decision rule is not a significance test: with three seeds it can be met by chance more often than a 5\% test would allow, and we did not correct for the number of secondary comparisons.

\paragraph{Development set.}
Configurations were chosen on FLORES+. The sealed set was not used for any choice, but it is web text from the same sources as the training pool.

\paragraph{Coverage.}
The guarantee holds for covered units only. Rare units, 0.03\% of occurrences at 64k, can still be split, and most of them are.

\paragraph{Languages.}
Results for smaller languages rest on few documents (15 for Awadhi, 17 for Konkani in the sealed set). Romanized Nepali is out of scope.

\paragraph{Units.}
The protected unit is a letter with its marks, not a full conjunct; we did not test whether protecting conjuncts would help.

\paragraph{Whitespace.}
sidskarki is not lossless, so its model predicts slightly less content than the others. We report a restricted comparison, but the arms are not perfectly matched.

\paragraph{Training mix.}
All arms read one mixed stream (40\% Nepali, 35\% English). A Nepali-only vocabulary such as sidskarki pays for the English and code in it; a model trained on Nepali alone might rank the tokenizers differently, and we did not test this.

\paragraph{Next steps.}
Our results point to concrete changes for a next version: rethink the synthetic joiner copy (dropping it helps ZWJ but hurts ZWNJ on FLORES+), find the cause of the ZWNJ loss, give more vocabulary to Sanskrit and the smaller Devanagari languages, where \sys{} loses to Yak, and train on a broader mix of sources so that the gains hold beyond text like our own. Testing at larger model scale and on downstream tasks would show whether the integrity guarantee matters there.

\section*{Ethical Considerations}

All training text comes from public datasets whose licences permit research use (Appendix~\ref{app:builds}); tokenizer licences are in Appendix~\ref{app:panel}.
Yak is released under CC BY-NC~4.0 and sidskarki under a community-use licence; we used both for evaluation and for non-released research models only, and we do not redistribute them or any model trained with them.
Web text can contain personal information and social bias, which a tokenizer's vocabulary may reflect.
Lower token counts reduce the cost of language technology for Devanagari-script languages: the Qwen3 tokenizer needs about five times as many tokens per word for Nepali as for English (Figure~\ref{fig:bias}), so where use is priced or limited per token, Nepali costs about five times as much per word. That saving holds against English-centred tokenizers; against other Devanagari-efficient ones the differences are a few percent (plain BPE needs 3\% fewer tokens than \sys{} on our training stream), and we did not measure end-to-end training or inference cost. The smaller languages in our evaluation remain under-served, and our results for them are the least certain.

\ifreview\else
\section*{Acknowledgements}

AI coding and writing assistants were used for implementation and for drafting; the author verified all analyses and takes responsibility for the content. We thank Dr.\ Bipendra Basnyat (University of Maryland, Baltimore County) for guidance on preparing this work for publication.
\fi

\bibliography{references}

\appendix

\section{Design Details}
\label{app:design}

\paragraph{Pre-tokenizer.}
The \texttt{o200k} pattern with two edits: every occurrence of the class \texttt{\textbackslash p\{M\}} is extended with U+200C and U+200D (four places), and the digit rule \texttt{\textbackslash p\{N\}\{1,3\}} becomes \texttt{\textbackslash p\{N\}}.
In the Hugging Face export the byte-level stage is applied with its own regular expression switched off; leaving it on would re-apply the GPT-2 pattern and split at vowel signs.

\paragraph{Protected unit.}
Compute extended grapheme clusters with Unicode 16.0 data, with the Indic conjunct rule (GB9c, added in Unicode 15.1) turned off.
Inside each cluster, insert a boundary before every Devanagari letter (General Category Lo, Script Devanagari) that is not the cluster's first code point.
Everything between a virama and the next letter, including a joiner or nukta, stays with the unit on the left.
Examples: \dev{स्कूल} $\rightarrow$ \dev{स्}\,\textbar\,\dev{कू}\,\textbar\,\dev{ल}; \dev{गर्नु} $\rightarrow$ \dev{ग}\,\textbar\,\dev{र्}\,\textbar\,\dev{नु}.
A unit is eligible for protection if it starts with a Devanagari letter and all its code points are Block~0 characters.

\paragraph{Block 1 selection.}
Eligible units of two or more code points are sorted by frequency in the training text.
A unit of characters $c_1 c_2 \dots c_k$ needs the chain of merges $c_1{+}c_2$, $c_1c_2{+}c_3$, \dots; its cost is the number of chain prefixes not yet selected.
Units are added in order until the next one would exceed the cap.
The final builds use a cap of 3\% of the vocabulary.

\paragraph{Merge bans.}
A candidate merge of byte strings $L$ and $R$ is allowed only if (1) both $L$ and $R$ are complete UTF-8 strings, or $L{+}R$ is a prefix of the encoding of a single character; (2) $L{+}R$ does not begin with a code point of category Mn, Mc or Me, or with a joiner; and (3) it does not cross a pre-token boundary.

\paragraph{Encoder.}
Within a pre-token, repeatedly merge the adjacent pair whose concatenation is a token with the lowest ID, leftmost first, until no pair qualifies.
This is the algorithm used by tiktoken; the Hugging Face export lists every split of every token as a merge so that it produces the same IDs.

\paragraph{Guarantee (sketch).}
Let $U$ be a covered unit.
(1)~While $U$ is not a single token it contains an adjacent pair that forms a Block~0 or Block~1 token, because Block~0 completes each character from its bytes and Block~1 contains the full chain for $U$.
(2)~These rank below every learned merge, so no learned merge is applied in the pre-token before $U$ is whole.
(3)~No Block~0 or Block~1 merge crosses the edge of $U$: a Block~0 token lies inside one character, and a Block~1 token starts with a letter followed only by marks or joiners, and every letter starts a unit.
(4)~Once $U$ is one token, later merges join whole tokens.
Hence no boundary falls inside $U$.
We test this separately on each export.

\FloatBarrier
\section{Builds and Training Data}
\label{app:builds}

\begin{table}[!htbp]
\centering
\small
\setlength{\tabcolsep}{2.6pt}
\begin{tabular}{lrrrr}
\toprule
\textbf{Build} & \textbf{Vocab.} & \textbf{Block 1} & \textbf{Cover.} & \textbf{Deva.\ IDs} \\
\midrule
\sys-32k & 32,768 & 983 & 99.910\% & 23,522 \\
\sys-64k & 65,536 & 1,966 & 99.967\% & 48,000 \\
\sys-128k & 131,072 & 3,932 & 99.978\% & 94,742 \\
\sys-250k & 250,000 & 7,500 & 99.981\% & 160,000 \\
\sys-NE-64k & 65,536 & 1,966 & 99.967\% & n/a \\
\bottomrule
\end{tabular}
\caption{Builds. \emph{Block~1}: merges that build the protected multi-character units. \emph{Cover.}: share of Devanagari unit occurrences covered, measured on the inventory sample (an earlier snapshot of the same sources). \emph{Deva.\ IDs}: the script budget $B_d$, counting Block~0, Block~1 and Devanagari learned merges.}
\label{tab:builds}
\end{table}

\paragraph{Mix.}
By UTF-8 bytes: Nepali 60\% (of which 1 point is the joiner copy), English 16\%, Hindi 8\%, Marathi 2.4\%, Sanskrit 2.4\%, smaller Devanagari languages 3.2\%, languages of Nepal 1.6\%, code 4\%, mathematics 2.4\%.
No document is repeated.
Text is deduplicated against every evaluation set; decontamination removed 1.06\% of input bytes.
Code is from the GitHub Code Clean dataset (\url{https://huggingface.co/datasets/codeparrot/github-code-clean}), restricted to MIT, Apache-2.0 and BSD licences.
Licences as stated on each dataset card: FineWeb-2, FineWeb-Edu and OpenWebMath ODC-By~1.0; Sangraha CC~BY~4.0; IndicCorp~v2 CC0 (stated in its README); HPLT~v2 CC0~1.0; the IRIIS Nepali corpus MIT; GitHub Code Clean Apache-2.0 for the collection, with each file under its own licence.

\paragraph{Availability.}
\ifreview We will release the \sys{} tokenizers at all four sizes in Hugging Face and tiktoken formats, the build and evaluation code, the pre-registration and the hashed list of sealed document IDs.\else The \sys{} tokenizers at all four sizes in Hugging Face and tiktoken formats, the build and evaluation code, the pre-registration and the hashed list of sealed document IDs are available at \url{https://github.com/SirAlchemist1/ancoda-tokenizer}; the tokenizers are also on Hugging Face at \url{https://huggingface.co/SirAlchemist1/ancoda-tokenizer}.\fi{} The code is released under the PolyForm Noncommercial License~1.0.0 and the other files under CC~BY-NC~4.0; both allow research and other non-commercial use, and commercial use needs a separate licence from \ifreview the authors\else Ancoda Labs\fi. Models trained with Yak or sidskarki are not released, given those tokenizers' non-commercial and community-use terms.

\paragraph{Choosing the script budget.}
At 64k and 128k we trained a small grid of budgets and scored them on FLORES+ with a rule fixed beforehand: among budgets that meet the English and Hindi floors, take the one with the lowest Nepali fertility. At 32k the budget keeps the 64k build's Devanagari share (48,000 of 64,256 learnable IDs). At 250k no budget met the rule, so the stated fallback applied (most pairwise wins, then lowest Nepali fertility): $B_d = 160{,}000$, with code and mathematics down-weighted to half, so the 250k mix differs slightly from the one above.
The sealed set played no part.

\FloatBarrier
\section{Compared Tokenizers}
\label{app:panel}

Table~\ref{tab:panel} lists where each compared tokenizer comes from and its licence.

\begin{table}[!htbp]
\centering
\scriptsize
\setlength{\tabcolsep}{2.5pt}
\begin{tabular}{@{}l>{\ttfamily}ll@{}}
\toprule
\textbf{Tokenizer} & \textbf{\rmfamily Hugging Face repository} & \textbf{Licence} \\
\midrule
Yak v1, v2 & \texttt{ampixa/yak-tokenizer} & CC BY-NC \\
sidskarki-64k & \texttt{sidskarki/nepali-bpe-tokenizer} & comm.-use \\
Arkios & \texttt{sajalregmi4/arkios-tokenizer} & Apache-2.0 \\
Sarvam-1 & \texttt{sarvamai/sarvam-1} & Sarvam NC \\
Sarvam-M & \texttt{sarvamai/sarvam-m} & Apache-2.0 \\
Sarvam-30B & \texttt{sarvamai/sarvam-30b} & Apache-2.0 \\
IndicBERT v2 & \texttt{ai4bharat/IndicBERTv2-MLM-only} & MIT \\
BLOOM & \texttt{bigscience/bloom-560m} & RAIL 1.0 \\
Llama-3 & \texttt{meta-llama/Meta-Llama-3-8B}$^\dagger$ & Llama 3 \\
Qwen2.5 & \texttt{Qwen/Qwen2.5-7B} & Apache-2.0 \\
Qwen3 & \texttt{Qwen/Qwen3-8B} & Apache-2.0 \\
Gemma 3 & \texttt{google/gemma-3-1b-it}$^\dagger$ & Gemma \\
HimalayaAI & \texttt{himalaya-ai/nepali-tokenizer-*} & none \\
GPT-4o & \texttt{o200k\_base} (tiktoken) & MIT \\
\bottomrule
\end{tabular}
\caption{Sources of the compared tokenizers. Yak counts as five tokenizers (v1 at 32k, 64k, 128k; v2 at 64k, 128k). $^\dagger$Loaded from a public mirror of the same tokenizer files. CC BY-NC is version 4.0; Sarvam NC is Sarvam's non-commercial licence; RAIL is the BigScience RAIL licence; Llama~3 and Gemma are the model owners' own licences. Licences are those stated on each model card. Qwen2.5 and Qwen3 give identical counts. HimalayaAI's three tokenizers (64k, 100k, 128k) state no licence: we only measured its tokenizers and do not copy or redistribute them. GPT-4o's \texttt{o200k\_base} is distributed with \texttt{tiktoken} (MIT).}
\label{tab:panel}
\end{table}

\FloatBarrier
\section{Full Tokenizer-Level Tables}
\label{app:tables}

\begin{table*}[!t]
\centering
\small
\setlength{\tabcolsep}{4.2pt}
\begin{tabular}{lrrrrrrrrrrr}
\toprule
\textbf{Tokenizer} & \textbf{npi} & \textbf{hin} & \textbf{eng} & \textbf{mai} & \textbf{bho} & \textbf{awa} & \textbf{mag} & \textbf{san} & \textbf{mar} & \textbf{hne} & \textbf{Deva.} \\
\midrule
\tabinput gen/flores_all.tex 
\bottomrule
\end{tabular}
\caption{Fertility on FLORES+ devtest for every tokenizer, each sentence encoded separately. Lowest value in each size class in bold. \emph{Deva.}\ is the unweighted mean of awa, bho, hin, mag, mai, npi and san. Sarvam-30B is within 0.0005 of Gemma~3 on every language. Language codes: npi Nepali, hin Hindi, eng English, mai Maithili, bho Bhojpuri, awa Awadhi, mag Magahi, san Sanskrit, mar Marathi, hne Chhattisgarhi.}
\label{tab:flores-all}
\end{table*}

\begin{table}[!htbp]
\centering
\scriptsize
\setlength{\tabcolsep}{2pt}
\begin{tabular}{@{}lrlrl@{}}
\toprule
 & \multicolumn{2}{c}{\textbf{FLORES+}} & \multicolumn{2}{c}{\textbf{Sealed}} \\
\cmidrule(lr){2-3}\cmidrule(lr){4-5}
\textbf{Competitor} & diff. & 95\% CI & diff. & 95\% CI \\
\midrule
\multicolumn{5}{l}{\textit{32k class}} \\
Yak v1 & $-$0.085 & [$-$0.088, $-$0.082] & $-$0.179 & [$-$0.194, $-$0.170] \\
\addlinespace
\multicolumn{5}{l}{\textit{64k class}} \\
Yak v2 & $-$0.039 & [$-$0.041, $-$0.037] & $-$0.151 & [$-$0.159, $-$0.143] \\
Yak v1 & $-$0.057 & [$-$0.060, $-$0.054] & $-$0.184 & [$-$0.199, $-$0.173] \\
sidskarki & $-$0.229 & [$-$0.236, $-$0.221] & $-$0.299 & [$-$0.326, $-$0.281] \\
Sarvam-1 & $-$0.451 & [$-$0.458, $-$0.444] & $-$0.509 & [$-$0.539, $-$0.489] \\
Arkios & $-$0.524 & [$-$0.532, $-$0.516] & $-$0.594 & [$-$0.624, $-$0.573] \\
HimalayaAI 64k & $-$0.336 & [$-$0.346, $-$0.326] & $-$0.419 & [$-$0.470, $-$0.386] \\
\addlinespace
\multicolumn{5}{l}{\textit{128k class}} \\
Yak v2 & $-$0.023 & [$-$0.025, $-$0.021] & $-$0.146 & [$-$0.155, $-$0.138] \\
Yak v1 & $-$0.039 & [$-$0.042, $-$0.037] & $-$0.183 & [$-$0.197, $-$0.172] \\
Sarvam-M & $-$1.165 & [$-$1.176, $-$1.154] & $-$1.207 & [$-$1.249, $-$1.177] \\
Llama-3 & $-$1.674 & [$-$1.688, $-$1.659] & $-$1.678 & [$-$1.732, $-$1.636] \\
Qwen & $-$3.922 & [$-$3.949, $-$3.895] & $-$3.881 & [$-$3.988, $-$3.795] \\
HimalayaAI 100k & $-$0.346 & [$-$0.357, $-$0.336] & $-$0.459 & [$-$0.509, $-$0.426] \\
HimalayaAI 128k & $-$0.314 & [$-$0.324, $-$0.304] & $-$0.421 & [$-$0.470, $-$0.389] \\
\addlinespace
\multicolumn{5}{l}{\textit{250k class}} \\
IndicBERT v2 & $-$0.122 & [$-$0.128, $-$0.115] & $-$0.136 & [$-$0.174, $-$0.111] \\
BLOOM & $-$0.369 & [$-$0.377, $-$0.360] & $-$0.386 & [$-$0.429, $-$0.356] \\
Gemma 3 & $-$0.490 & [$-$0.497, $-$0.484] & $-$0.555 & [$-$0.594, $-$0.528] \\
Sarvam-30B & $-$0.490 & [$-$0.497, $-$0.484] & $-$0.555 & [$-$0.594, $-$0.529] \\
GPT-4o & $-$0.723 & [$-$0.734, $-$0.712] & $-$0.815 & [$-$0.861, $-$0.784] \\
\bottomrule\end{tabular}
\caption{\sys{} minus competitor, Devanagari mean fertility, with paired bootstrap 95\% intervals. FLORES+: seven languages. Sealed: 11 groups. HimalayaAI 100k is compared with \sys-128k. Every interval is below zero.}
\label{tab:deva-ci}
\end{table}

\paragraph{Nepali intervals at 64k.}
\sys-64k minus Yak~v1: FLORES+ $-$0.0058 [$-$0.0093, $-$0.0024]; sealed $-$0.0084 [$-$0.0088, $-$0.0080].
Minus Yak~v2: FLORES+ $-$0.0192 [$-$0.0221, $-$0.0163]; sealed $-$0.0208.
Minus sidskarki: FLORES+ $+$0.0809 [$+$0.0733, $+$0.0884]; Aya $+$0.034; web $+$0.057; sealed $+$0.075 [$+$0.074, $+$0.077].
\sys-NE-64k minus sidskarki: Aya $-$0.011 [$-$0.016, $-$0.005]; FLORES+ $+$0.035; web $+$0.011; sealed $+$0.031.

\begin{table}[!htbp]
\centering
\footnotesize
\setlength{\tabcolsep}{3.5pt}
\begin{tabular}{@{}lrrrr@{}}
\toprule
 & \multicolumn{2}{c}{\textbf{FLORES+ Nepali}} & \multicolumn{2}{c}{\textbf{Sealed Nepali}} \\
\cmidrule(lr){2-3}\cmidrule(lr){4-5}
\textbf{Tokenizer} & mean & $\geq$4 tok. & mean & $\geq$4 tok. \\
\midrule
\sys-64k & 1.451 & 3.21\% & 1.308 & 1.91\% \\
Yak v1 64k & 1.457 & 3.56\% & 1.316 & 2.19\% \\
Yak v2 64k & 1.470 & 3.54\% & 1.329 & 2.17\% \\
sidskarki-64k & \textbf{1.370} & \textbf{2.45\%} & \textbf{1.232} & \textbf{1.39\%} \\
Plain BPE (arm D) & 1.490 & 3.80\% & 1.338 & 2.25\% \\
\bottomrule
\end{tabular}
\caption{Spread of Nepali fertility: mean tokens per word and share of words that need four or more tokens. For every tokenizer the median word is one token and the 90th percentile two; the 95th percentile is three, except sidskarki on sealed text (two). FLORES+: 18,701 words; sealed: 3,475,674 words.}
\label{tab:spread}
\end{table}

\paragraph{Sealed-set losses on smaller groups.}
\sys-64k loses to Yak~v2 on Bhojpuri ($+$0.019, 172 documents), Maithili ($+$0.030, 258) and Newari ($+$0.024, 450), and \sys-128k loses the same three to Yak~v2 128k.
\sys-250k loses to IndicBERT~v2 on Hindi ($+$0.009) and Marathi ($+$0.041).

\begin{table}[!htbp]
\centering
\small
\begin{tabular}{lrr}
\toprule
\textbf{Tokenizer} & \textbf{Code} & \textbf{Math} \\
\midrule
\sys-32k & 345.5 & 323.1 \\
Yak v1 32k & \textbf{336.1} & \textbf{317.0} \\
\addlinespace
\sys-64k & 311.6 & 295.8 \\
Yak v1 64k & \textbf{305.1} & 292.1 \\
Yak v2 64k & 310.9 & 297.1 \\
Arkios & 311.5 & \textbf{273.7} \\
sidskarki-64k & 488.1 & 447.5 \\
\addlinespace
\sys-128k & 283.4 & 276.6 \\
Yak v1 128k & \textbf{282.1} & \textbf{276.1} \\
Yak v2 128k & 286.8 & 279.7 \\
\addlinespace
\sys-250k & \textbf{266.2} & \textbf{263.8} \\
IndicBERT v2 & 316.4 & 273.6 \\
\bottomrule
\end{tabular}
\caption{Tokens per kilobyte on held-out code (565 sealed documents) and mathematics (364), lower is better. Lowest in each class in bold. \sys{} minus Yak~v1, with paired bootstrap 95\% intervals: code $+$9.5 [$+$8.1, $+$10.7] at 32k, $+$6.5 [$+$4.5, $+$8.3] at 64k, $+$1.4 [$-$1.7, $+$3.8] at 128k; mathematics $+$6.1 [$+$5.0, $+$7.3], $+$3.7 [$+$2.3, $+$4.8], $+$0.5 [$-$0.8, $+$1.5].}
\label{tab:code}
\end{table}

\paragraph{Targets set in advance.}
Before the final builds we fixed fertility targets for each size.
Four were missed: Nepali at 64k (target below 1.445, measured 1.451), a stretch target for English at 64k (below Yak~v1's 1.388, measured 1.414), English at 32k within 2\% of Yak~v1 (1.572 against 1.538) and Nepali at 128k below Yak~v1 (1.374 against 1.370).
The integrity, joiner, coverage, Hindi and remaining English targets were met.

\FloatBarrier
\section{Model-Level Test: Details}
\label{app:m9}

\paragraph{Training.}
AdamW with $\beta=(0.9, 0.95)$, weight decay 0.1 on matrices only, peak learning rate $10^{-3}$, linear warm-up over 153 steps, cosine decay to $10^{-4}$, gradient clipping at 1.0, bfloat16 autocast.
Each step is 128 sequences of 1,024 tokens (131,072 tokens); a run is 7,630 steps.
Weights are drawn from $\mathcal{N}(0, 0.02^2)$; no dropout, no bias terms.
Runs used one Intel Arc Pro B60 GPU (24\,GB), about 10 hours each: 180.9 hours for the 18 runs (arms A--F, three seeds each), from the run manifests, excluding evaluation and the pilot.

\paragraph{Tokens.}
No special tokens inside a document; one end-of-text ID after each.
sidskarki defines no such ID, so one is added and its embedding table has 64,001 rows; plain BPE reserves no special IDs, so its table has 65,537. Arms A, B, E and F have 65,536. With tied embeddings and 25,698,816 non-embedding parameters in every arm, the totals are 59,253,248 (A, B, E, F), 59,253,760 (D) and 58,467,328 (C).
Tokens per byte on the stream: \sys-64k 0.1510, Yak~v1 0.1511, Yak~v2 0.1534, plain BPE 0.1464, sidskarki 0.2158.

\paragraph{Equal-bytes checkpoint.}
For each seed, $B^*$ is the smallest amount of text any of arms A, B, C has read after 1.0B tokens; this is always arm~C's (4.80 to 4.81\,GB).
The checkpoint is the first step at which an arm has read at least $B^*$. Arm~A reaches $B^*$ at steps 5,397 to 5,402 and arm~B at 5,408 to 5,413; arm~C reaches it at the end of its run (step 7,630). The extension arms use the same per-seed targets: plain BPE (D) reaches them at steps 5,245 to 5,249, Yak~v2 (E) at 5,488 to 5,494 and arm~F at 5,395 to 5,400.

\begin{table*}[!t]
\centering
\footnotesize
\setlength{\tabcolsep}{6pt}
\begin{tabular}{@{}lllrrrrrc@{}}
\toprule
\textbf{\sys{} minus} & \textbf{Checkpoint} & \textbf{Text} & \textbf{Seed 1} & \textbf{Seed 2} & \textbf{Seed 3} & \textbf{Mean} & \textbf{s.d.} & \\
\midrule
\tabinput gen/m9_pairs.tex 
\bottomrule
\end{tabular}
\caption{Paired BPB differences behind Table~\ref{tab:m9}, A minus the other arm, for each seed, with mean and standard deviation; negative favours \sys{}. The mark is the verdict of the pre-registered rule (Table~\ref{tab:m9}).}
\label{tab:m9pairs}
\end{table*}

\paragraph{Joiner tokens.}
Of the 633 joiner-containing tokens that occur in the joiner test text, 389 never occur in the training stream; they cost 23.3 bits on average, more than a uniform guess (16 bits), against 12.4 bits for tokens seen at least 1,000 times (Spearman $\rho = -0.46$ between training frequency and cost). Measured against the same documents without joiners, the bits spent on joiner-containing tokens are 69--76\% of arm~A's extra bits in every seed, on both ZWJ and ZWNJ text (73--76\% and 69--73\%).

\paragraph{Amendments.}
(1)~After tokenizing the stream and before any full run, we found that sidskarki reproduces only 640 of 1,000 sampled training documents exactly. We added a secondary comparison restricted to evaluation documents it reproduces exactly.
(2)~After the core runs, we registered an extension: a plain byte-level BPE tokenizer trained on the same text (joiner copy included) and pre-tokenizer as \sys-64k, without protected units, bans or a script budget (three seeds), and two further seeds for Yak~v2. The plain tokenizer is lossless (1,000 of 1,000 sampled documents), needs 0.1464 tokens per byte on the stream, and has FLORES+ fertility 1.490 for Nepali, 1.378 for Hindi and 1.330 for English, against 1.451, 1.340 and 1.414 for \sys-64k: the design moves vocabulary from English to Devanagari. The registered text said this tokenizer had no joiner copy; it was in fact trained on counts that include the copy, which we found after its three runs had finished and recorded in the pre-registration on 18 November. Its models read 6.82\,GB in 1.0B tokens. Against it, \sys{} shows no measurable difference on Nepali at either checkpoint or on Deva-11 at equal bytes; plain BPE is better on Deva-11 at equal tokens. Against Yak~v2, \sys{} is better on all four primary comparisons.
(3)~After the joiner result and the token-level analysis, we registered arm F: \sys-64k rebuilt without the joiner copy (95 joiner entries, all from natural text), three seeds, predicted to be better than arm~A on both joiner sets. Rebuilding changes the whole merge list, not only the joiner entries. Result: F better on ZWJ text at both checkpoints (mean $-$0.097 BPB at equal tokens, $-$0.101 at equal bytes); no measurable difference on ZWNJ text ($-$0.005 at both) or on sealed Nepali and Deva-11. On FLORES+ (secondary, no prediction): ZWJ $-$0.009 at equal tokens (no measurable difference) and $-$0.013 at equal bytes (F better); ZWNJ $+$0.112 and $+$0.111 (F worse); misspelled text $+$0.0015 at equal bytes (F worse) and no difference at equal tokens.

\begin{table}[!htbp]
\centering
\footnotesize
\setlength{\tabcolsep}{4pt}
\begin{tabular}{@{}lrrr@{}}
\toprule
\textbf{Sealed group} & \textbf{Docs} & \textbf{Exact} & \textbf{Rate} \\
\midrule
Nepali & 28,094 & 22,572 & 80.3\% \\
English & 3,576 & 3,551 & 99.3\% \\
Hindi & 1,352 & 1,082 & 80.0\% \\
Code & 565 & 97 & 17.2\% \\
Newari & 450 & 449 & 99.8\% \\
Marathi & 401 & 237 & 59.1\% \\
Mathematics & 364 & 322 & 88.5\% \\
Maithili & 258 & 234 & 90.7\% \\
Bhojpuri & 172 & 169 & 98.3\% \\
Sanskrit & 155 & 141 & 91.0\% \\
Angika & 138 & 128 & 92.8\% \\
Chhattisgarhi & 46 & 44 & 95.7\% \\
Other Devanagari & 20 & 18 & 90.0\% \\
Konkani & 17 & 8 & 47.1\% \\
Awadhi & 15 & 15 & 100\% \\
\midrule
All & 35,623 & 29,067 & 81.6\% \\
\bottomrule
\end{tabular}
\caption{Sealed documents that sidskarki-64k reproduces exactly, decode(encode($x$))\,=\,$x$. On FLORES+ the rate is 91.9--100\% per language (Nepali 99.5\%). HimalayaAI, also SentencePiece, reproduces 77.8\% of sealed Nepali documents (99.2\% on FLORES+ Nepali). The byte-level tokenizers, including GPT-4o's, reproduce every document.}
\label{tab:roundtrip}
\end{table}

\paragraph{Restricted comparison.}
On the sealed Nepali documents that sidskarki reproduces exactly (22,572 of 28,094), A minus C is $-$0.0205 at equal tokens and $-$0.0097 at equal bytes; for Deva-11 it is $-$0.0330 and $-$0.0147.
All four meet the rule for ``A better''.

\begin{table*}[!t]
\centering
\small
\setlength{\tabcolsep}{4.5pt}
\begin{tabular}{lrrrcc@{\hspace{14pt}}rrrcc}
\toprule
 & \multicolumn{5}{c}{\textbf{Equal tokens}} & \multicolumn{5}{c}{\textbf{Equal bytes}} \\
\cmidrule(lr){2-6}\cmidrule(lr){7-11}
\textbf{Text} & \textbf{A} & \textbf{B} & \textbf{C} & \textbf{vs B} & \textbf{vs C} & \textbf{A} & \textbf{B} & \textbf{C} & \textbf{vs B} & \textbf{vs C} \\
\midrule
\tabinput gen/m9_groups.tex 
\bottomrule
\end{tabular}
\caption{Bits per byte for every evaluation group (mean of three seeds). A: \sys-64k, B: Yak~v1 64k, C: sidskarki-64k. \win{}~A better, \lose{}~A worse, \tie{}~no measurable difference, by the pre-registered rule applied to the three paired differences. FLORES+ sentences are short and are scored without context, which raises BPB for every arm.}
\label{tab:m9-groups}
\end{table*}

\FloatBarrier
\section{Corrections Made During the Study}
\label{app:corrections}

We list the errors we found in our own pipeline, because several changed a verdict.

\paragraph{Counting convention.}
Our first scoreboard encoded each FLORES+ file as one string.
SentencePiece models emit extra tokens at each line break in that setting, which raised sidskarki's Nepali fertility from 1.370 to 1.445 and turned a loss for \sys-64k into an apparent tie.
All results in this paper encode each sentence separately.

\paragraph{Sealed-set labels.}
One script paired documents with language labels by position while the loader returned them in a different order, mislabelling about 39\% of documents.
The first sealed table was discarded and recomputed with documents joined by identifier.

\paragraph{Joiner sources.}
Sixty-five sealed documents had been used as sources for synthetic joiner text. They were removed (35,688 to 35,623 documents); no result changed.

\paragraph{Independent recount.}
A second implementation that shares no code with the first changed three verdicts: English at 250k against IndicBERT~v2 moved from a narrow win to a tie, and two Marathi losses were found (against Sarvam-1 at 64k and IndicBERT~v2 at 250k).

\end{document}